\documentclass[a4paper,fleqn, 11pt]{cas-sc}
\usepackage{setspace}

\usepackage[numbers,square,sort&compress]{natbib}
\usepackage{amsmath,amsfonts}
\usepackage{algorithmic}
\usepackage{algorithm}
\usepackage{array}
\usepackage{subfig}
\usepackage{textcomp}
\usepackage{url}
\usepackage{verbatim}
\usepackage{graphicx}
\usepackage{booktabs}
\usepackage{enumitem}
\usepackage{xcolor}
\usepackage{bm}
\usepackage{makecell}
\usepackage{multirow}
\usepackage{threeparttable}


\ExplSyntaxOn
\bool_gset_true:N \g_stm_nologo_bool
\ExplSyntaxOff

\begin{document}
\let\WriteBookmarks\relax
\def\floatpagepagefraction{1}
\def\textpagefraction{.001}
\renewcommand{\printorcid}{}

\author[1]{Ying Yang}
\ead{neily032@student.ubc.ca}
\credit{Conceptualization, Methodology, Software, Writing -- original draft, Writing -- review \& editing}

\author[1]{Chenxuanyin Zou}
\credit{Data curation, Validation, Writing -- review \& editing}

\author[1]{Tianwei Zhao}
\credit{Validation, Writing -- review \& editing}

\author[1]{Qiangqiang Mao}
\credit{Writing -- review \& editing}

\author[1]{Jiayang Ren}
\credit{Validation}

\author[1]{Yankai Cao}
\fnmark[*]
\ead{yankai.cao@ubc.ca}
\credit{Conceptualization, Supervision, Validation, Writing -- review \& editing}
\cortext[cor1]{Corresponding author.}

\shorttitle{MSNNP for Non-convex Multistage Stochastic Optimization}
\shortauthors{Y. Yang et~al.}

\affiliation[1]{organization={Department of Chemical and Biological Engineering},
                addressline={University of British Columbia}, 
                city={Vancouver},
                postcode={V6T 1Z4}, 
                country={Canada}}

\title[mode=title]{A Neural Network-based Framework for Non-convex Multistage Stochastic Optimization}

\begin{abstract}
Many sequential decision problems, such as energy system operation and inventory management, are modeled as multistage stochastic optimization (MSSO) problems. 
Standard solution methods have limitations: the extensive form (EF) grows exponentially with the number of stages and scenarios, and stochastic dual dynamic programming (SDDP) relies on convexity and does not apply directly to non-convex problems. 
This paper proposes Multistage Stochastic Neural Networks Programming (MSNNP), a learning-based optimization framework that combines neural networks with mathematical programming.
Following the approximate dynamic programming principle, MSNNP trains stage-specific neural networks to approximate cost-to-go functions, and embeds the trained networks as constraints in the stagewise subproblems. The networks are trained offline once and reused across horizons and scenario sets.
We further adapt an error-propagation bound showing that the approximation error at each stage is bounded by the sum of downstream stagewise Bellman residuals.
This result implies conditional uniform convergence of the learned functions and motivates a progressive stagewise fine-tuning procedure that reduces error accumulation.
Experiments on resource allocation, inventory management, and hydrothermal generation problems compare MSNNP with the EF and SDDP. 
For convex instances, MSNNP obtains objective values within 0.14\% of both benchmarks while maintaining tractable solution times. 
For non-convex instances with up to 36 stages, MSNNP generates solutions in under 500 seconds. In these instances, standard SDDP does not apply directly, and the EF cannot be constructed for large instances with the available computational resources. 
These results indicate that MSNNP supports constrained sequential decision-making in large-scale and non-convex settings.
\end{abstract}


\maketitle
\onehalfspacing

\section{Introduction}
Sequential decision-making under uncertainty \citep{powell_framework_SP_2019} arises in many applications, such as energy system operation \citep{Liu_RLenergy_2023, MSROhydro_2023}, inventory management \citep{IC_2022}, and resource allocation.
In these settings, decisions must be updated as new information becomes available, while satisfying operational constraints and accounting for their effects on future stages.
Multistage stochastic optimization (MSSO) offers a systematic framework for modeling such problems by representing both sequential decision-making (multistage) and uncertainty in relevant parameters (stochastic) \citep{MSSObook}, and its solution methods have been studied extensively \citep{SDDP_review_2025}.

Two widely used approaches for solving MSSO are extensive form (EF) and stochastic dual dynamic programming (SDDP). EF represents the entire problem as a single deterministic-equivalent optimization model by enumerating all possible scenarios. Although EF provides an exact solution for a finite scenario tree, its size grows exponentially with the number of stages and uncertainty realizations, limiting its computational scalability and practicality. 
SDDP \citep{91MP} addresses this difficulty by decomposing the problem across stages and constructing piecewise-linear approximations of the cost-to-go functions using supporting hyperplanes. It alternates between forward passes that generate trial values and backward passes that refine these approximations. Its standard form relies on assumptions such as convexity and stagewise independence, making direct application to non-convex problems difficult.
Extensions relax the convexity requirement through Lagrangian cuts for binary states \citep{SDDiP}, Lipschitz cuts and regularization \citep{Ahmed_SLDP_2022, Zhang_Sun_MINLP_2022}, and dynamically refined relaxations \citep{Fullner_NCNBD_2022}.
However, they rely on iterative forward and backward passes that repeatedly solve mixed-integer or non-convex stage problems to global optimality, and the resulting cuts must be regenerated whenever the horizon or the scenario set changes.

From a broader perspective, the value function approximation underlying SDDP follows the core idea of approximate dynamic programming (ADP) \citep{DP,ADP}: replacing computationally expensive evaluations of future costs with tractable approximations. 
ADP is closely related to reinforcement learning (RL) in the machine learning community, where sequential decision problems are commonly formulated as Markov decision processes and neural networks (NNs) can be used to approximate value functions or policies \citep{powell_framework_SP_2019,IC_2022}. 
For example, adaptive dynamic programming with neural approximators has been applied to smart-grid energy management \citep{Yuan_ADPgrid_2022}, and heuristic dynamic programming to real-time flow control \citep{Liu_HDPriver_2021}.
For multistage stochastic problems, \citet{func_learn_2023} proposed value function gradient learning, which fits a parametric approximation of the value function to its gradients in large-scale convex problems. These studies demonstrate the potential of learned approximations for sequential decision-making.
However, their extension to constrained MSSO with non-convex stage problems and cross-stage approximation-error control remains limited. An important challenge is therefore to combine flexible cost-to-go approximations with explicit stagewise constraints while limiting error accumulation over long planning horizons. 

Motivated by these challenges and the approximation principle of ADP, we propose \emph{Multistage Stochastic Neural Networks Programming} (MSNNP) for large-scale, non-convex MSSO problems. 
Specifically, MSNNP trains NNs to learn stage-specific cost-to-go functions, converts the trained NNs into mixed-integer linear constraints, and embeds them within stagewise subproblems.
Decisions are then obtained by minimizing the sum of the immediate cost and the approximated future cost, subject to the corresponding stage constraints. This design combines flexible NN approximation with explicit optimization of current decisions and accommodates both convex and non-convex problems. 
Additionally, MSNNP can be trained \emph{offline} once and reused \emph{online} across varying horizons and instances, so that the offline training cost can be amortized over many instances.
The main contributions are summarized as follows:
\begin{enumerate}[label=\textbf{\roman*)}, left=0pt]
    \item MSNNP approximates the cost-to-go functions with trained NNs and embeds them as mixed-integer linear constraints, enabling its applicability to both convex and non-convex MSSO problems without requiring convexity or dual information. 
    On convex problems, MSNNP generates solutions of comparable quality to those obtained by EF and SDDP. On non-convex problems, where standard SDDP does not apply directly and the large EF models cannot be constructed, it provides feasible solutions.
    \item MSNNP constructs its approximations through a backward process, avoiding explicit full scenario-tree enumeration and the repeated forward-backward process used by SDDP. This design reduces the computational growth caused by increased problem complexity. 
    In the experiments, it solves instances with up to 36 stages, which contain 1.501 \(\times 10^{17}\) scenarios, with online solution times below 500 seconds. In contrast, the corresponding EF models could not be constructed with the available computational resources.
    \item We adapt an error propagation bound for MSNNP, showing that the error of each NN-based cost-to-go function is bounded by the sum of the downstream stagewise Bellman residuals. This further establishes conditional uniform convergence: if all stagewise residuals converge to zero, then the NN-based functions converge to their exact counterparts. This analysis motivates a progressive stagewise fine-tuning mechanism that updates a limited window of downstream models to reduce the error propagation.
    Experimental results show that the mechanism improves the objectives obtained by the standard MSNNP, with larger improvements for longer-horizon non-convex instances.
\end{enumerate}

The remainder of the paper is organized as follows. Section \ref{Preliminaries} provides background on MSSO, the extensive form, and SDDP. Section \ref{mymethod} introduces the MSNNP framework: its architecture, training process, error analysis, fine-tuning strategy, and NN reformulation are presented in Sections \ref{Architecture}-\ref{NNrefor}. Related work is reviewed in Section \ref{relwork}. 
Section \ref{results} details the experimental setup and results on resource allocation, inventory management, and hydrothermal generation problems.
Section \ref{conclusion} concludes the paper.
\section{Theoretical Foundations}
\label{Preliminaries}
We begin by formulating the MSSO problem and introducing the Extensive Form (EF), the traditional method for converting MSSO into a deterministic equivalent. Additionally, we discuss SDDP, which is widely recognized as a state-of-the-art approach for solving MSSO.

\subsection{Multistage Stochastic Optimization}
MSSO is a framework for sequential decision-making under uncertainty. The timing of uncertainty realizations relative to decisions leads to two common structures: \emph{hazard-decision} and \emph{decision-hazard}. In the hazard-decision setting, the uncertainty \(\xi_t\) is observed before the stage-\emph{t} decision is selected, whereas in the decision-hazard setting, the decision is selected before \(\xi_t\) is observed. In the following sections, we focus on the hazard-decision setting unless stated otherwise. The proposed framework can also be adapted to the decision-hazard setting by changing the information available when each decision is determined. Under the hazard-decision information structure, an MSSO can be generally written as: 
\begin{align}
\label{MSSO_ori}
    &\min _{\substack{x_1,\dots,x_T,\\ y_1,\dots,y_T}}\ \left\{\mathbb{E}_{\boldsymbol{\xi}} \left[ \sum_{t=1}^{T} C_t(x_t, y_t, \xi_t) \right] \right\} \\
    & \text{s.t.} \quad \quad \ (x_t,y_t) \in \mathcal{D}_t(x_{t-1},\xi_t),\ t=1, \ldots, T \notag
\end{align}
where \(x_0\) is the given initial state. The uncertainty process \(\boldsymbol{\xi}=(\xi_1,\ldots,\xi_T)\) is assumed to be stagewise independent, \(\xi_t \sim \mathbb{P}_t\) indicates uncertainty at stage \emph{t}, which follows a probability distribution \(\mathbb{P}_t\). All decisions use only the information available up to the current stage and satisfy nonanticipativity. \(x_t\) and \(y_t\) represent the state and decision variables at stage \(t\), respectively. The state variable \(x_t\) evolves to the next stage and is determined by prior decision variables. The cost function at each stage is given by \(C_t\). The operator \(\mathbb{E}_{\boldsymbol{\xi}}\) denotes the expectation taken with respect to the uncertainty. 
The set \(\mathcal{D}_t(x_{t-1},\xi_t)\) denotes the joint feasible region of the stage-\(t\) variables, which depends on the previous-stage state \(x_{t-1}\) and the observed uncertainty \({\xi}_t\). For simplicity, we write this feasible region as \(\mathcal{D}_t\) in the following sections unless its dependence on \(x_{t-1}\) and \(\xi_t\) must be stated explicitly. The MSSO problem can be rewritten in a nested reformulation:
\begin{flalign}
\label{MSSOnest}
\mathbb{E}_{\xi_1}\Biggl[ \min_{\substack{(x_1,y_1)\\\in \mathcal{D}_1}} \Biggl\{
    C_1(x_1,y_1,\xi_1) +\mathbb{E}_{\xi_2} \Biggl[\min_{\substack{(x_2,y_2)\\\in \mathcal{D}_2}} \Biggl\{
    C_2(x_2,y_2,\xi_2)+ \cdots + \mathbb{E}_{\xi_T} \Biggl[\min_{\substack{(x_T,y_T)\\\in \mathcal{D}_T}}
    \{C_T(x_T,y_T,\xi_T)\}
\Biggr] 
    \Biggr\}
        \Biggr]
            \Biggr\}
            \Biggr]
\end{flalign}

To further reformulate it into a dynamic form, we introduce \(Q_t\) to denote the stagewise cost function, which is further decomposed into two components: the immediate cost function \(C_t\) and the future cost-to-go function \(V_t\).
\begin{align}
\label{Eq3}
    & Q_t(x_{t-1},\xi_t) = \min_{(x_t,y_t)\in\mathcal{D}_t}\ [C_t(x_t,y_t,\xi_t) + V_{t+1}(x_t)]\\
    & \text{where} \quad V_{t+1}(x_t) = \mathbb{E}_{\xi_{t+1}}[Q_{t+1}(x_t,\xi_{t+1})] \notag \\
    & \text{with terminal condition} \quad V_{T+1}(x_T) = 0 \notag
\end{align}

\subsection{Extensive Form}
In stochastic programming, the EF \citep{1991SAA} provides a deterministic equivalent of the original stochastic problem by explicitly enumerating the complete scenario paths and formulating them as a single optimization problem. Specifically, EF can be presented as:
\begin{align}
\label{EF}
    & \min_{\substack{ \{x_{t,j},y_{t,j}\}^{T,N}_{t=1,j=1} } }  \sum_{j=1}^N p^j \sum_{t=1}^T C_t(x_{t,j},y_{t,j},\xi_{t,j})\\
    & \text{s.t.} \quad (x_{t,j},y_{t,j})\in \mathcal{D}_t(x_{t-1,j}, \xi_{t,j}), \; \forall t,j \notag \\
    & \quad \quad \; x_{t,j} = x_{t,k}, y_{t,j} = y_{t,k}, \forall t, \; \forall j,k : \; \xi_{1:t,j} = \xi_{1:t,k} \notag
\end{align}

where \(N = S^{T}\) is the total number of scenarios, determined by \(S\), the number of per-stage scenarios. Although \(S\) is assumed to be constant across stages for simplicity, this formulation can be easily extended to stage-dependent \(S_t\). And \(p^j\) denotes the probability associated with scenario \(j\), where \(p^j \geq 0\) and \(\sum^N_{j=1}p^j=1\). The nonanticipativity constraints require scenarios with the same uncertainty history up to stage \emph{t} to share the same stage-\(t\) decisions.

Although EF provides a deterministic equivalent for MSSO, it suffers from the well-known \emph{curse of dimensionality}. Specifically, its computational burden grows exponentially with the number of stages \emph{T} and per-stage scenarios \emph{S}, rendering EF intractable for practical problems with long planning horizons.

\subsection{Stochastic Dual Dynamic Programming}
Although the nested MSSO is given in Eq. \ref{MSSOnest}, the decision variables cannot be determined independently as they are coupled across future stages. SDDP is an efficient algorithm designed to solve MSSO problems. Its core idea is to approximate the expected cost-to-go function by iteratively constructing a piecewise-linear lower approximation through supporting hyperplanes (cuts). SDDP achieves this by performing two passes across all stages \(t=1,\ldots,T\) in each iteration. During the \emph{forward pass} (from \(1\) to \(T\)), a new sequence of trial values is obtained by solving the problem using the approximation, constructed by the existing cuts. In the \emph{backward pass} (from \(T\) to \(2\)), the algorithm computes the Lagrange multipliers associated with the constraints at each stage and trial value. These multipliers are then used to generate new cuts that update the approximation. By propagating these cuts backward through the stages, SDDP progressively improves the approximation of the cost-to-go function. The algorithm continues iterating until the gap between the lower and upper bounds falls below a specified tolerance, indicating that the approximated cost-to-go functions are sufficiently accurate. Despite its effectiveness, standard SDDP still faces several limitations, including the convexity assumption, computational complexity, and challenges in handling mixed-integer problems. The detailed procedure and limitations of standard SDDP are shown in Algorithm \ref{alg:sddp} and further discussed in Appendix \ref{APPSDDP}.

\section{Multistage Stochastic Neural Networks Programming}
\label{mymethod}
\begin{figure}[pos=htbp]
  \centering
    \includegraphics[width=0.81\linewidth]{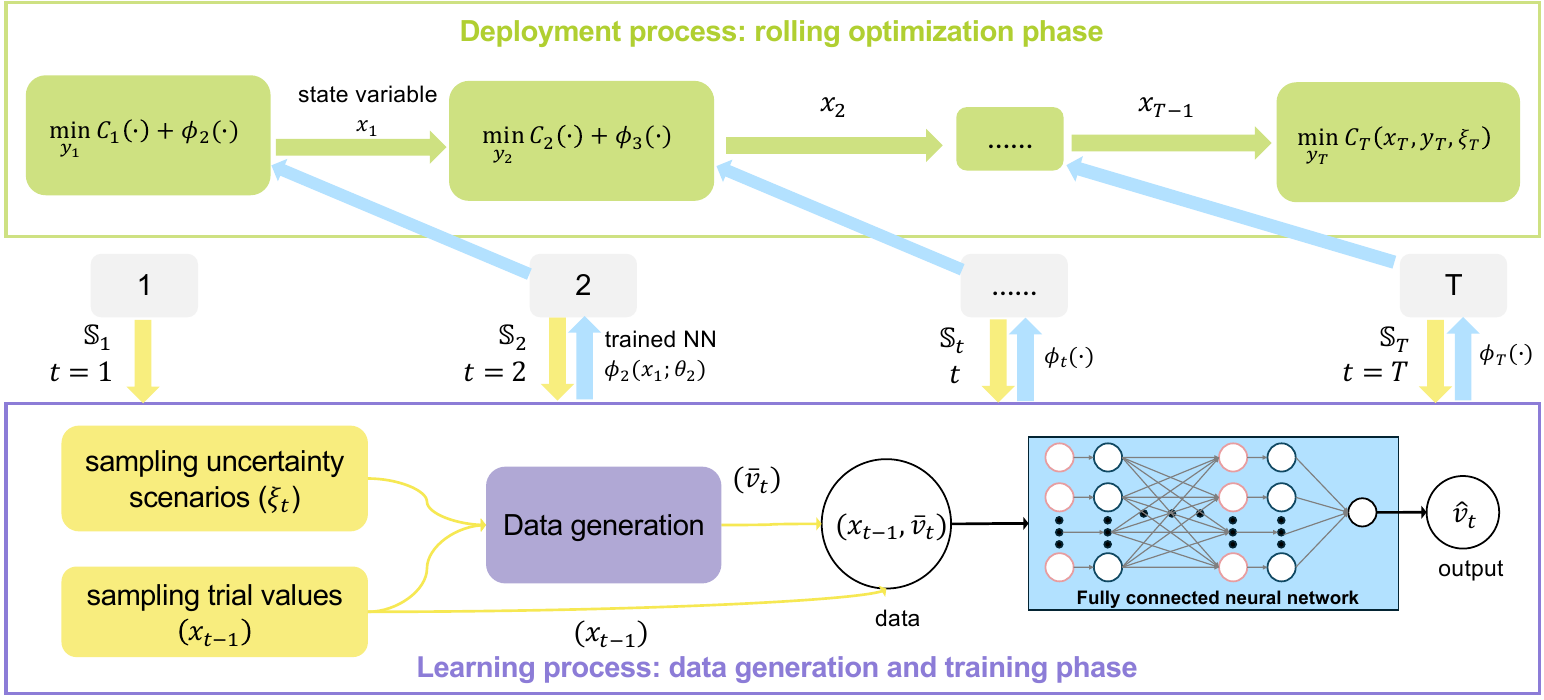}
  \caption{Flowchart of MSNNP. The lower purple box shows the learning process, including data generation and training, whereas the upper green box presents the deployment process (corresponding to the rolling optimization phase). The data flow is denoted by yellow arrows, and blue arrows represent the transfer and use of the trained NNs. Notably, once trained and embedded, the networks can be reused without retraining for problem instances that share the same structure and remain within the state and uncertainty ranges represented by the training data.}
  \label{flowfig}
\end{figure}

To overcome these limitations, we propose MSNNP, a novel approach for solving large-scale non-convex MSSO problems. By leveraging trained NNs to approximate cost-to-go functions and integrating them into the optimization framework, MSNNP effectively handles both convex and non-convex settings. Furthermore, a fine-tuning procedure is developed to mitigate potential error accumulation across stages, enhancing accuracy in complex and long-horizon instances. The full workflow of MSNNP is presented in Figure \ref{flowfig}.

\subsection{Architecture of MSNNP}
\label{Architecture}
Motivated by the inherent limitations of aforementioned approaches, we develop a neural network-based approach that employs trained NNs to approximate the cost-to-go functions at each stage:
\begin{align}
\label{mynnt} 
\hat{V}_t(x_{t-1}) = \phi_t(x_{t-1}; \theta_t), \quad \text{where } \phi_t: \mathbb{R}^{n_x} \to \mathbb{R}
\end{align}
where $\hat{V}_t$ denotes an approximation of the cost-to-go function $V_t$, \(n_x\) is the input dimension. \(\phi_t\) represents a trained NN parameterized by \(\theta_t\), including weights and biases. Specifically, each \(\phi_t\) takes the state variable (\(x_{t-1}\)) as input and outputs the estimated future cost from stage \emph{t} onward.

To integrate the trained NNs into the optimization framework, we employ the Big-M method for reformulation, as detailed in Section \ref{NNrefor}. These reformulated NNs are then used as surrogates for the expected cost-to-go functions in MSSO, allowing the stage-\(t\) subproblem to be expressed as:
\begin{align}
\label{MSSONT}
\hat{Q}_t(x_{t-1}, \xi_t)=\min_{(x_t,y_t) \in \mathcal{D}_t} [C_t(x_t,y_t,\xi_t) + \phi_{t+1}(x_t;\theta_{t+1})]
\end{align}
Compared to Eq. \ref{Eq3}, Eq. \ref{MSSONT} employs NNs as surrogate cost-to-go functions to directly output approximated future costs, thereby avoiding the exhaustive enumeration of all possible scenarios as EF does in Eq. \ref{EF}. This results in a significantly smaller and more tractable problem. Consequently, the proposed method yields a deterministic approximation that effectively mitigates the \emph{curse of dimensionality}. 
Unlike the piecewise-linear cuts of standard SDDP, the trained networks can represent non-convex cost-to-go functions, so the same framework applies to non-convex stage problems.

\subsection{Training Process}
\label{training}
We develop a single backward pass procedure that alternates between data generation and training. Specifically, the process begins at the final stage \(T\), where the subproblem contains no future cost term. First, we randomly generate \emph{K} trial values of the state variable \(x\) within its feasible range at stage \(T-1\). For each trial value, we solve the stage-\emph{T} subproblem across \(S\) scenarios and compute the expected cost \(\bar{v}_T\), which serves as the future cost for stage \(T-1\). These \emph{K} input-output pairs \((x_{T-1}, \bar{v}_T)\) are then used to train the NN for stage \(T\), denoted as \(\phi_{T}\).

At each subsequent stage, we use the trained NN \(\phi_{t+1}\) to evaluate the expected cost \(\bar{v}_t\), generate a new dataset of \emph{K} input-output pairs, and train the corresponding stage-specific NN \(\phi_{t}\). Assuming that each trained NN accurately approximates its stage's cost function, this process is repeated from stage \(T-1\) back to stage 1. The details of the training process are shown in Algorithm \ref{myalg}. 

Notably, MSNNP learns generalizable cost-to-go functions in the form of NNs rather than instance-specific supporting hyperplanes, as used in standard SDDP. 
After offline training, the stage-specific NNs may be reused without retraining for other problem instances, provided that the instances share the same mathematical structure and compatible stage definitions, and that their reachable states remain within the state domains represented in the training data. 
When the scenario set changes, the new scenarios should be drawn from the same underlying uncertainty distribution. Section \ref{results_convex} evaluates this reuse across the tested horizons and scenario sets.

\begin{algorithm}[h]
\caption{Training Process of MSNNP} \label{myalg}
\small
\begin{algorithmic}[1]
\STATE \textbf{Initialize} 

\(\phi_{T+1} = 0\), uncertainty set \(\mathbb{S}_t\), feasible region \(\mathcal{X}_t\), \(t=1,\ldots,T\)
\STATE{\textbf{for}} {\(t = T, \ldots, 1\)} \textbf{do}
    \STATE \hspace{0.5cm} draw \emph{S} samples \(\{\xi_{t,j}\}_{j=1}^{S}\) from \(\mathbb{S}_t\)
    \STATE \hspace{0.5cm} draw \emph{K} trial values $\{x^{i}_{t-1}\}_{i=1}^{K}$ from \(\mathcal{X}_{t-1}\)
    \STATE \hspace{0.5cm} \textbf{for} {\(i=1,\ldots,K\) and \(j = 1, \ldots, S\)} \textbf{do} \hfill \textcolor{black}{\textbullet\ data generation}
        \STATE \hspace{1cm} \(
        v_{t,j}^i = \min\limits_{(x_t,y_t)\in\mathcal{D}_t(x^i_{t-1},\xi_{t,j})}[C_t(x_t,y_t,\xi_{t,j}) + \phi_{t+1}(x_t;\theta_{t+1})]
        \)
        \STATE \hspace{1cm} \(\bar{v}_{t}^i = \sum_{j=1}^{S}p^jv_{t,j}^i\)
    \STATE \hspace{0.5cm} \textbf{end for}
    \STATE \hspace{0.5cm} train NN \(\phi_{t}\) on dataset \(\{(x_{t-1}^i,\bar{v}_t^i)\}^K_{i=1}\) \hfill \textcolor{black}{\textbullet\ training}
\STATE{\textbf{end for}}
\end{algorithmic}
\end{algorithm}

\textit{\textbf{Remark 1:}} The dataset is split into training and validation sets. The validation loss is used as an empirical criterion for model selection, and a trained network is accepted for deployment when its validation loss falls below a predefined threshold. 
However, a low validation loss on finitely sampled states does not guarantee uniform approximation accuracy over the complete state domain. The next section establishes an error-propagation result that holds when valid uniform Bellman-residual bounds are available.

\textit{\textbf{Remark 2:}} For problems with a small number of uncertainty scenarios, the sampled scenarios can be equivalent to the actual uncertainty set. For problems involving a large-scale uncertainty set, sampling techniques such as Monte Carlo simulation are utilized to reduce computational burden while maintaining solution accuracy.

\subsection{Error Propagation and Conditional Convergence}
\label{error_convergence}
For a bounded continuous function $f$, define the stage-$t$ Bellman operator as:
\begin{equation}
\label{eq:bellman_operator}
(\mathcal{T}_t f)(x_{t-1}) = \mathbb{E}_{\xi_t} \left[ \min_{(x_t,y_t)\in \mathcal{D}_t(x_{t-1},\xi_{t})}
\left\{ C_t(x_t,y_t,\xi_t)+f(x_t) \right\} \right]
\end{equation}
The exact cost-to-go functions satisfy $V_t=\mathcal{T}_tV_{t+1}$ and $V_{T+1}=0$. Consistent with Algorithm~\ref{myalg}, let $\phi_{T+1}=0$ and define the stagewise Bellman residual as:
\begin{equation}
\label{eq:bellman_residual}
r_t(x_{t-1}) = \phi_t(x_{t-1};\theta_t) - (\mathcal{T}_t\phi_{t+1})(x_{t-1})
\end{equation}

\noindent\textbf{Proposition 1 (Stagewise error propagation).}
Assume that the feasible set $\mathcal{D}_t(x_{t-1},\xi_t)$ is nonempty and the stagewise
minimization problem has a finite globally optimal solution. Assume further that every feasible next state satisfies \(x_{t}\in\mathcal{X}_{t}\), and that the value functions and neural networks are bounded on their corresponding state domains. Let $\varepsilon_t\geq 0$ be a uniform residual bound such that:
\begin{equation}
\label{eq:uniform_residual}
|r_t(x_{t-1})| \leq \varepsilon_t, \qquad \forall x_{t-1}\in\mathcal{X}_{t-1}
\end{equation}
Then
\begin{equation}
\label{eq:error_propagation}
\left\| \phi_t-V_t \right\|_{\infty,\mathcal{X}_{t-1}} \leq \sum_{k=t}^{T}\varepsilon_k, \qquad t=1,\ldots,T
\end{equation}

\noindent\textit{Proof:}
For any bounded functions $f$ and $g$, Bellman monotonicity and translation invariance \citep{DPOC_2010,nonexpansive_1980} imply:
\begin{equation}
\label{eq:bellman_nonexpansive}
\left\| \mathcal{T}_t f-\mathcal{T}_t g \right\|_{\infty,\mathcal{X}_{t-1}} \leq 
\left\| f-g \right\|_{\infty,\mathcal{X}_{t}}
\end{equation}
Therefore,
\begin{align}
\label{eq:error_recursion}
\left\|\phi_t-V_t\right\|_{\infty,\mathcal{X}_{t-1}}
&\leq \left\| \phi_t-\mathcal{T}_t\phi_{t+1} \right\|_{\infty,\mathcal{X}_{t-1}} \notag\\
& + \left\| \mathcal{T}_t\phi_{t+1} -\mathcal{T}_tV_{t+1} \right\|_{\infty,\mathcal{X}_{t-1}} \notag\\
&\leq \varepsilon_t+ \left\| \phi_{t+1}-V_{t+1} \right\|_{\infty,\mathcal{X}_{t}}
\end{align}
Because $\phi_{T+1}=V_{T+1}=0$, backward induction gives Eq. \ref{eq:error_propagation}. \hfill $\#$

\noindent\textbf{Conditional uniform convergence.}
Let $\phi_t^{(m)}$ denote the trained network after refinement level $m$. If the corresponding uniform residual bounds satisfy:
\begin{equation}
\varepsilon_t^{(m)}\rightarrow 0, \qquad t=1,\ldots,T
\end{equation}
then
\begin{equation}
\label{eq:uniform_convergence}
\max_{1\leq t\leq T} \left\| \phi_t^{(m)}-V_t \right\|_{\infty,\mathcal{X}_{t-1}}
\leq
\sum_{k=1}^{T}\varepsilon_k^{(m)} \rightarrow 0
\end{equation}
Thus, the neural network-based cost-to-go functions converge uniformly to their exact counterparts whenever all stagewise uniform Bellman residuals converge to zero.

\subsection{Progressive Stagewise Fine-tuning}
\label{finetuning}
In Algorithm \ref{myalg}, we assume that the trained NN at stage \(t+1\) accurately approximates the cost-to-go function when solving the stage-\(t\) subproblem. However, \emph{error accumulation} may arise, where inaccuracies at later stages propagate backward and potentially degrade the decision quality at earlier stages, particularly in complex and long-horizon settings. 

To address this issue, we develop a fine-tuning procedure. This procedure involves conducting a validation process before propagating \(\phi_t\) from stage \(t\) to stage \(t-1\). If \(\phi_t\) fails to meet predefined validation criteria, indicating excessive error accumulation, we initiate a backtrack step through at most \(\Delta t\) downstream stages (from \(t+1\) to \(t+\Delta t\)). During this procedure, these NNs are updated in backward order so that each regenerated target uses the latest downstream approximation. The targets for \(\phi_t\) are subsequently regenerated, and \(\phi_t\) is fine-tuned using the augmented dataset. This refinement continues until the validation threshold is satisfied or the maximum number of refinement rounds \(R_\mathrm{max}\) is reached, thereby effectively mitigating error accumulation. The detailed procedure is shown in Algorithm \ref{psft_alg}.

\textit{\textbf{Remark 3:}} The backtrack window size \(\Delta t\) is a tunable hyperparameter that depends on the complexity of the problem. In practice, a large window is often unnecessary. In our experiments, setting \(\Delta t\leq 3\) is sufficient to reduce the accumulated error to an acceptable level.
\begin{algorithm}[H]
\caption{Progressive Stagewise Fine-tuning}
\label{psft_alg}
\small
\begin{algorithmic}[1]
\STATE{\textbf{for}} {\(t = T-1, \ldots, 1\)} \textbf{do}
\STATE \hspace{0.5cm} initialize \(\rho\) = 0
    \STATE \hspace{0.5cm} \textbf{while} {validation loss \(L_t\geq\) threshold} and \(\rho\) \( < R_\mathrm{max}\) \textbf{do}
        \STATE \hspace{1cm} set the effective window as \(w_t = \min(\Delta t,T-t)\)
        \STATE \hspace{1cm} \textbf{for} {\(k = w_t, \ldots, 1\)} \textbf{do}
            \STATE \hspace{1.5cm} generate additional samples
            \STATE \hspace{1.5cm} fine-tune \(\phi_{t+k}\) using the augmented set
        \STATE \hspace{1cm} \textbf{end for}
        \STATE \hspace{1cm} re-train \(\phi_t\) with updated downstream models
        \STATE \hspace{1cm} reevaluate \(L_t\) and set \(\rho=\rho+1\)
    \STATE \hspace{0.5cm} \textbf{end while}
\STATE \textbf{end for}
\end{algorithmic}
\end{algorithm}

\subsection{Neural Network Reformulation}
\label{NNrefor}
To integrate the trained NN into the optimization problem (Eq. \ref{MSSONT}), it is essential to provide its mathematical representation. Our focus is on ReLU-based NN, though the approach can be easily extended to other architectures if needed. ReLU networks consist of piecewise-linear and continuous functions, enabling exact formulation in a MILP framework \citep{relurefor, omlt}. In this work, we employ the Big-M \citep{bigM}, a widely used method. Specifically, one neuron \(z^{\ell}\) in the \(\ell\)-th layer of a ReLU-based NN can be expressed as:
\begin{align}
\label{neuron}
    z^{\ell} = \max(0, \bm{w}^{\text{T}} \bm{z}^{{\ell}-1} + b)
\end{align}
where \(\bm{z}^{{\ell}-1}\) indicates outputs of last layer, and \(\bm{w}\) and \(b\) represent the corresponding weights and bias, respectively. Then, Eq. \ref{neuron} can be reformulated by Big-M method:
\begin{align}
\label{bmrefor}
    & z^{\ell} \geq 0; \quad z^{\ell} \geq (\bm{w}^\text{T} \bm{z}^{{\ell}-1} + b) \\
    & z^{\ell} \leq (\bm{w}^\text{T} \bm{z}^{{\ell}-1} + b) - (1-\sigma)\mathrm{LB} \notag \\
    & z^{\ell} \leq \sigma \mathrm{UB} \notag
\end{align}
where \(\sigma \in \{0,1\}\) indicates the activation status of the neuron, and LB and UB indicate the lower and upper bounds of \((\bm{w}^\text{T} \bm{z}^{{\ell}-1} + b)\), respectively.

\section{Related Work}
\label{relwork}
\textbf{Approximations for multistage stochastic programs.} Several studies learn cost-to-go approximations to accelerate or replace SDDP. \citet{NeuSDDP} learn a mapping from problem instances to piecewise-linear value functions in a low-dimensional space, which accelerates SDDP on new instances, and \citet{TranSDDP_2024} use a Transformer to generate SDDP cuts. \citet{func_learn_2023} fit parametric value-function approximations to value-function gradients, while \citet{DVFN_2023} approximate the value functions with input convex neural networks. These learned approximations rely on convexity, either through cuts or through convex function classes, which keeps the stage problems tractable but excludes non-convex stage problems. Such problems are instead handled by decomposition methods with valid cuts: the multistage extensions discussed in Section~1 and, for two-stage programs, Lagrangian and lift-and-project cuts \citep{Chen_Luedtke_Lagrangian_2022, Bodur_strengthened_2017} and non-convex generalized Benders decomposition \citep{Li_NGBD_2011, Li_Grossmann_GBD_2019}.

\textbf{Optimization over trained neural networks.} Trained ReLU networks can be embedded exactly in mixed-integer linear programs \citep{2018DNNtoMIP,relurefor,2020strongMIPforDNN}. Partition-based formulations balance the tightness and size of these models \citep{partrelu}. \citet{2022COA} compare alternative formulations for problems with neural network surrogates. Furthermore, software such as OMLT \citep{omlt} and JANOS \citep{JAnos} automates these formulations. In stochastic programming, \citet{2022Neu2sp} embed a network that approximates the expected second-stage cost into a two-stage stochastic program.

\textbf{Reinforcement learning for sequential decisions.} Deep reinforcement learning has been applied to inventory control \citep{2022MSOMbeer,IC_2022} and production planning \citep{DRL_Plan_2022}. 
\citet{RL_survey_2021} and \citet{DRL_review_2021} review deep reinforcement learning for combinatorial optimization, including transportation networks.
These approaches usually handle constraints through the design of the action space or through post-processing, rather than by solving a constrained optimization problem at each stage.

\section{Results \& Discussion}
\label{results}
\subsection{Experimental Setup}
\label{setup}
All experiments were run on a MacBook with an Apple M3 Pro processor with 12 cores and 18 GB of memory, running the macOS 14.1 operating system. Python with the Pyomo package \citep{pyomo} was used to model the problems. The OMLT \citep{omlt} was used to transform the trained neural networks into mathematical representations and embed them in the optimization models. Gurobi \citep{gurobi} was employed to solve the resulting models, the EF models, and the stagewise subproblems in SDDP. The code and data used to reproduce all experiments will be available upon publication.

\textbf{Problem Setting:} To validate the performance of our approach, we conduct comprehensive experiments on three widely studied stochastic problems from the literature: 1. Quadratic Resource Allocation Problem (QRAP) \citep{QRAP}, which possesses a closed-form solution and is used to verify the correctness of the proposed MSNNP by comparing the generated decision policies with the known closed-form solutions.
2. Inventory Management Problem (IMP) \citep{2002inventory}, which provides a convex benchmark and is utilized to conduct a thorough performance comparison among EF, SDDP, and MSNNP.
3. Hydrothermal Generation Problem (HTGP) \citep{91MP}, which presents a non-convex problem and is used to highlight the efficacy of MSNNP in non-convex settings where traditional methods become inapplicable or intractable. 
Detailed descriptions of these problems are provided in Appendix \ref{APPsetting}.

\textbf{Evaluation protocol:} For the stochastic test problems (IMP and HTGP), all reported objective values are out-of-sample estimates. We hold out 10\% of the historical data, which is not used to build the EF model, construct the SDDP cuts, or train the MSNNP networks. All three methods are simulated stage by stage on these held-out scenarios, and each reported objective value is the average total cost over them.

\begin{table}[pos=htbp]
\centering
\small
\caption{Training and data generation time}
\label{tab_train}
\begin{tabular}{@{}cccrrr@{}}
\toprule
Problem & Trials & T-S & \makecell[c]{Total\\scenarios} & \makecell[c]{Training\\(s)} & \makecell[c]{Data gen.\\(s)} \\
\midrule
\multirow{11}{*}{\shortstack{IMP\\convex}} & \multirow{11}{*}{800} & 9-3 & \(1.968\times10^{4}\)& 265.25 & 157.73 \\
&& 12-3 & \(5.314\times10^{5}\) & 363.58  & 224.35 \\
&& 15-3 & \(1.435\times10^{7}\) & 418.34  & 266.48  \\
&& 18-3 & \(3.874\times10^{8}\) & 566.17  & 349.63  \\
&& 24-3 & \(2.824\times10^{11}\) & 646.88  & 428.23  \\
&& 36-3 & \(1.501\times10^{17}\) & 987.18  & 678.87  \\
\cmidrule(lr){3-6}
&& 9-4 & \(2.621\times10^{5}\)  & 275.13 & 215.60  \\
&& 9-5 & \(1.953\times10^{6}\)  & 280.09 & 259.55  \\
&& 9-6 & \(1.008\times10^{7}\)  & 279.02  & 308.18  \\
&& 9-7 & \(4.035\times10^{7}\)  & 280.93 & 405.31  \\
&& 9-8 & \(1.342\times10^{8}\)  & 278.67 & 494.89  \\
\midrule
\multirow{4}{*}{\shortstack{HTGP\\non-convex}} & \multirow{4}{*}{60} & 12-3 & \(5.314\times10^{5}\) & 30.92 & 29.25 \\
&& 15-3 & \(1.435\times10^{7}\) & 39.12 & 37.01 \\
&& 24-3 & \(2.824\times10^{11}\) & 62.59 & 56.52 \\
&& 36-3 & \(1.501\times10^{17}\) & 94.93 & 85.11 \\
\bottomrule
\end{tabular}
\end{table}

\subsection{Data Generation \& Training Time}
\label{time_train}
We report data generation and training times in Table \ref{tab_train}, while solving times of NN-embedded optimization models for each problem are provided in the corresponding subsections. For clarity, we use the notation \emph{T-S} to indicate the experimental setup, where \emph{T} represents the number of stages and \emph{S} denotes the number of per-stage scenarios, resulting in a total of \(S^T\) scenarios. Notably, we do not report the data generation and training time for the QRAP because, in this simple setting, the process is completed in seconds.
As shown in Table \ref{tab_train}, the training time increases with the number of stages and trial values, where the required number of trial values depends on the complexity and feasible region of the state variables. Although the \emph{offline} training and data generation time grow with problem complexity, they do not impact the \emph{deployment phase}'s solving time of the proposed method. Moreover, the data generation and training processes are inherently parallelizable, which offers the potential to significantly reduce the offline time, particularly for large-scale problems.

\subsection{Results of Problems with Closed-form Solution}
First, we aim to evaluate the accuracy of the decision policies generated by MSNNP. To this end, we conduct experiments on the Quadratic Resource Allocation Problem (QRAP), a well-known problem for which the closed-form solution (CFS) is available. Additionally, because the QRAP is a deterministic problem, the number of uncertainty scenarios is set to 1 for this evaluation. The detailed problem description is provided in Appendix \ref{QRAP_details}. 

\begin{figure}[pos=htbp]
  \centering
  \subfloat[\footnotesize MSNNP-derived functions (\(\hat{V}_t(x_{t-1})\))\label{fig:policyDNN}]{%
    \includegraphics[width=0.48\linewidth]{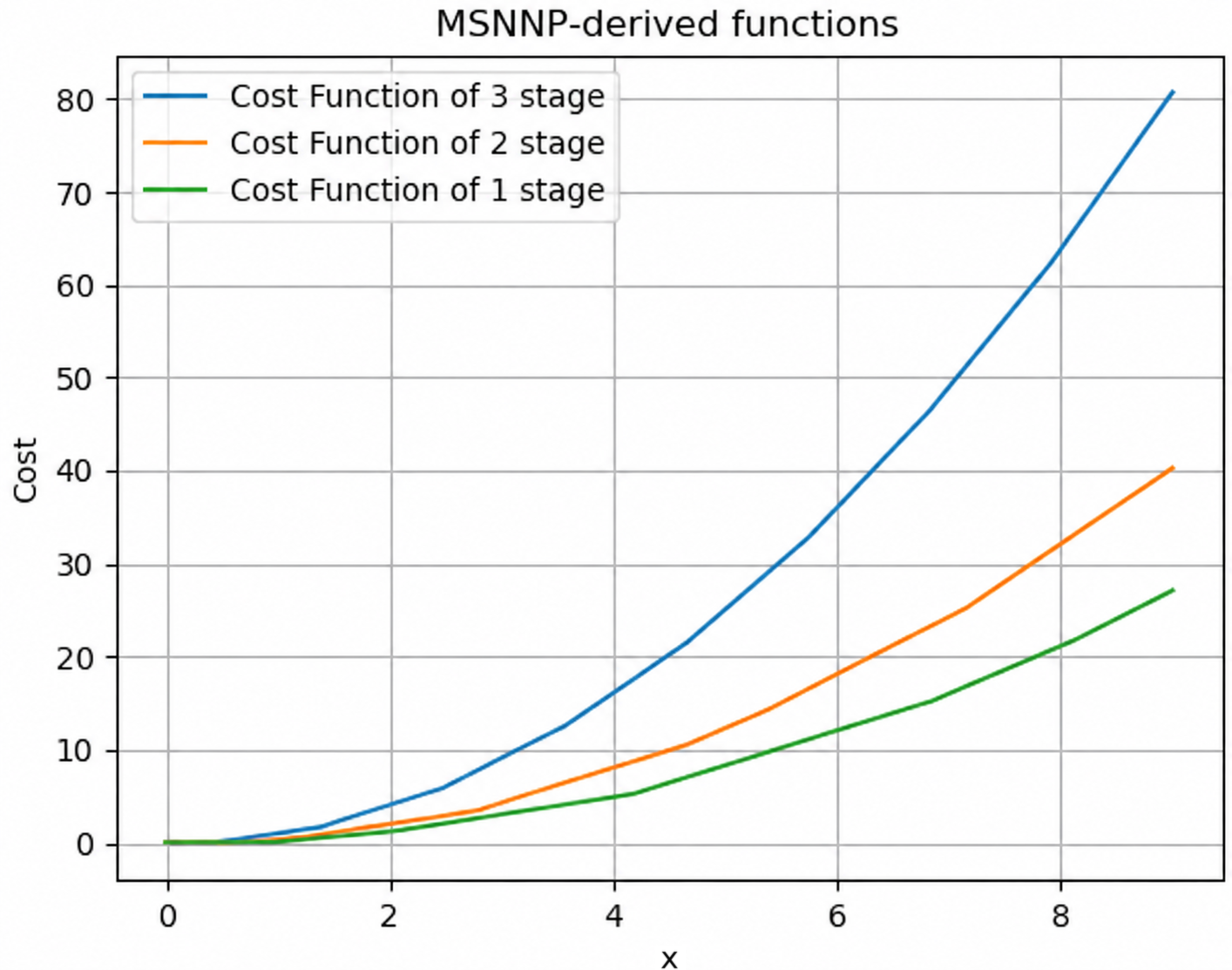}}
  \hfill
  \subfloat[\footnotesize Closed-form solutions (\(V_t(x_{t-1})\))\label{fig:policyori}]{%
    \includegraphics[width=0.48\linewidth]{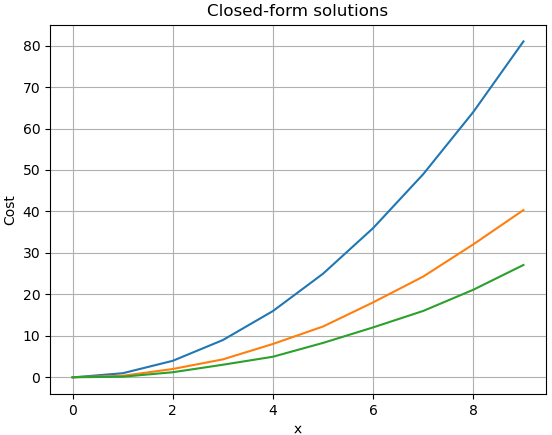}}
  \caption{Comparison of cost-to-go functions: MSNNP vs. CFS for the QRAP instance ($M_\mathrm{res}=9, N_\mathrm{unit} = 3$)}
  \label{Policy_QRAP}
\end{figure}

Specifically, Table \ref{tab_QRAP} compares the objective values obtained using CFS, EF, SDDP, and the proposed MSNNP for three QRAP instances. Compared to more complex and high-dimensional problems, this simplified test case provides a direct illustration of the cost-to-go approximations learned by MSNNP. Figure \ref{fig:policyDNN} and Figure \ref{fig:policyori} demonstrate the approximate cost-to-go functions derived from MSNNP and their exact counterparts obtained from CFS, respectively, for the instance with \(M_\mathrm{res}=9, N_\mathrm{unit}=3\). Here \(M_\mathrm{res}\) indicates the total resources available and \(N_\mathrm{unit}\) denotes the number of units among which these resources are distributed. Since this comparison focuses on solution quality and all methods can be solved in seconds, Table \ref{tab_QRAP} reports objective values only.
\begin{table}[pos=htbp]
\centering
\small
\caption{Objective-value comparison on QRAP}
\label{tab_QRAP}
\begin{tabular}{@{}lrrrr@{}}
\toprule
\multirow{2}{*}{Problem} & \multicolumn{4}{c}{Objective} \\
\cmidrule(l){2-5}
 & CFS & EF & SDDP & MSNNP \\
\midrule
\(M_\mathrm{res}=9,\ N_\mathrm{unit}=3\)  & 27.00  & 27.00  & 27.00  & 27.00  \\
\(M_\mathrm{res}=30,\ N_\mathrm{unit}=7\) & 128.57 & 128.57 & 128.57 & 128.57 \\
\(M_\mathrm{res}=80,\ N_\mathrm{unit}=7\) & 914.29 & 914.29 & 914.29 & 914.29 \\
\bottomrule
\end{tabular}
\end{table}

The results in Table \ref{tab_QRAP} indicate that the objective values obtained by MSNNP, SDDP, and EF match the CFS benchmark for all tested QRAP instances. Furthermore, the comparison in Figure \ref{Policy_QRAP} confirms that the MSNNP-derived cost-to-go approximations (\(\hat{V}_t(x_{t-1})\), Figure \ref{fig:policyDNN}) closely match the corresponding functions (\(V_t(x_{t-1})\), Figure \ref{fig:policyori}). These results indicate that MSNNP is capable of providing decisions with accuracy comparable to those of the CFS benchmark.

\subsection{Results of Convex Problems}
\label{results_convex}
In this subsection, we evaluate the performance of the three methods under convex settings. To this end, we test a classical single-product Inventory Management Problem (IMP) with varying numbers of stages and scenarios, while fixing the number of state and decision variables to one at each stage. Demand serves as the source of uncertainty, with the base demand data shown in Figure \ref{IMPdemand}. Detailed configurations are provided in Appendix \ref{IMP_details}. The results are presented in Table \ref{tab_IMP}, where all three methods are applied under consistent problem settings. Notably, since IMP is originally formulated as a maximization problem, we negate all objective values in Tables \ref{tab_IMP} and \ref{tab_general} to maintain consistency with the minimization-based formulations used throughout this paper. Therefore, in the context of IMP, a more negative objective value indicates better performance.
\begin{table}[pos=htbp]
\centering
\small
\begin{threeparttable}
\caption{Performance comparison on convex problems}
\label{tab_IMP}
\begin{tabular}{@{}rrrrrrr@{}}
\toprule
\multirow{2}{*}{T-S} & \multicolumn{3}{c}{Solving time (s)} & \multicolumn{3}{c}{Objective} \\
\cmidrule(lr){2-4} \cmidrule(l){5-7}
 & EF & SDDP & MSNNP & EF & SDDP & MSNNP \\
\midrule
9-3  & 25.51    & 422.44  & 105.85 & $-$1606.50 & $-$1606.50 & $-$1606.33 \\
12-3 & 2369.37  & 580.01  & 130.16 & $-$2230.50 & $-$2230.46 & $-$2229.53 \\
15-3 & 28004.83 & 740.48  & 173.90 & $-$2597.00 & $-$2597.00 & $-$2596.18 \\
18-3 & /        & 1580.30 & 243.01 & /          & $-$3499.63 & $-$3497.77 \\
24-3 & /        & 3270.57 & 335.99 & /          & $-$4783.50 & $-$4780.11 \\
36-3 & /        & 4848.39 & 451.27 & /          & $-$7221.00 & $-$7211.40 \\
\midrule
9-4 & 467.34   & 435.22 & 117.81 & $-$1570.50 & $-$1570.50 & $-$1570.33 \\
9-5 & 16874.48 & 435.67 & 117.99 & $-$1602.00 & $-$1602.00 & $-$1601.83 \\
9-6 & /        & 432.80 & 108.64 & /          & $-$1580.62 & $-$1580.45 \\
9-7 & /        & 441.24 & 124.78 & /          & $-$1590.75 & $-$1590.58 \\
9-8 & /        & 441.29 & 109.55 & /          & $-$1586.25 & $-$1586.08 \\
\bottomrule
\end{tabular}
\begin{tablenotes}
\footnotesize
\item /: model cannot be constructed with the available computational resources.
\end{tablenotes}
\end{threeparttable}
\end{table}

From Table \ref{tab_IMP}, we observe that MSNNP achieves decisions comparable to those of EF and SDDP. The maximum objective gap between MSNNP and EF is less than \(0.044\%\), and the maximum gap between MSNNP and SDDP is less than \(0.133\%\). This highlights the high solution quality of the proposed method. 
From a computational perspective, EF's solving time increases rapidly with the number of stages or scenarios, becoming intractable when \(T\geq18\) or \(S\geq6\). In contrast, SDDP and MSNNP effectively mitigate \emph{the curse of dimensionality}, maintaining acceptable solving time across all tested settings, thus offering significant computational advantages over EF. As reported in Table \ref{tab_train}, when offline training and data generation are included, MSNNP requires more total runtime on smaller instances, but is faster than SDDP for horizons of 18 stages or more.

\begin{figure}[pos=htbp]
  \centering
  \subfloat[\footnotesize Solving Time vs. Number of Stages\label{time_stage}]{%
    \includegraphics[width=0.7\linewidth]{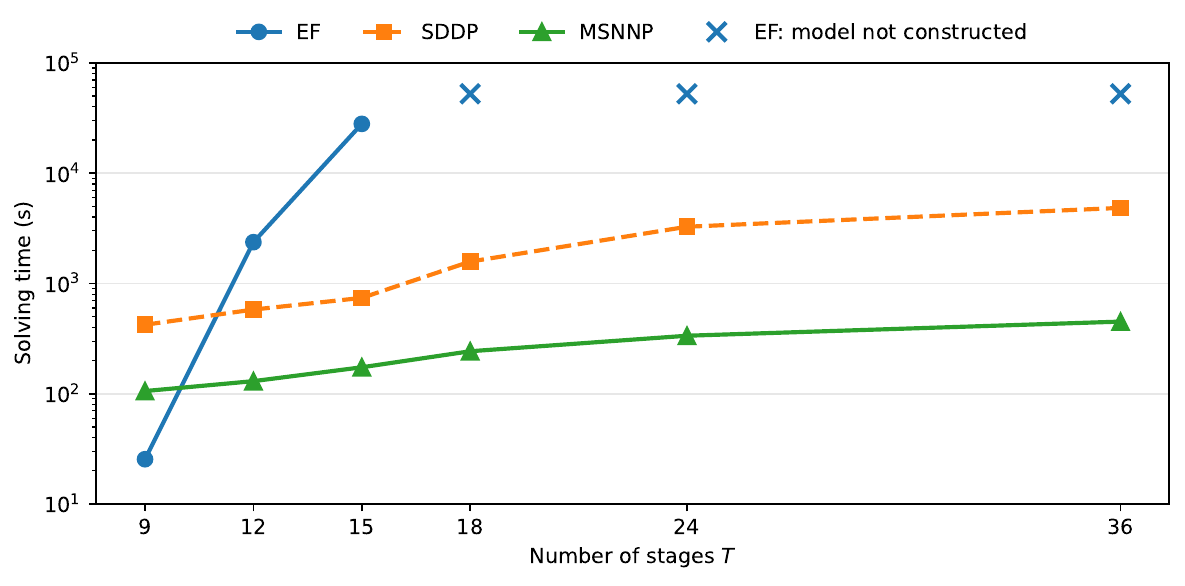}
  }

  \subfloat[\footnotesize Solving Time vs. Number of per-stage scenarios\label{time_scenario}]{%
    \includegraphics[width=0.7\linewidth]{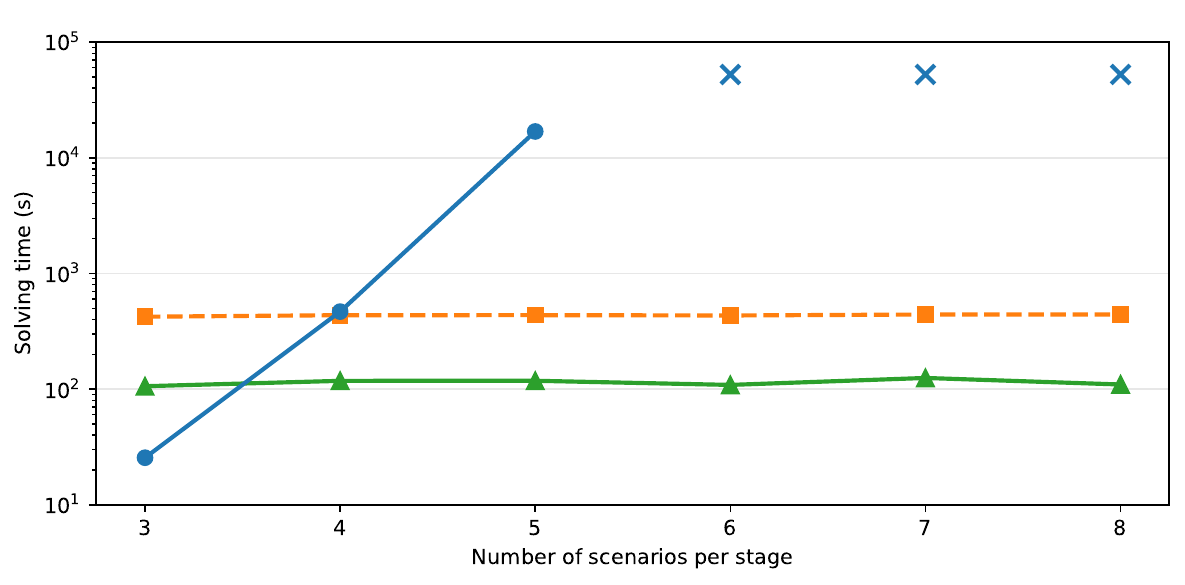}
  }
  \caption{Solving time of different methods}
  \label{IMPtime}
\end{figure}

To provide a more intuitive comparison, Figure \ref{IMPtime} presents two line charts showing how solving time scales with the number of stages and per-stage scenarios. Within the tested range, MSNNP exhibits the lowest growth in solving time with respect to stages among the three methods. Figure \ref{time_scenario} shows that the solving times of MSNNP and SDDP are much less sensitive to the number of per-stage scenarios. Both methods avoid constructing the full scenario tree, whereas the size of the EF model increases rapidly as the number of per-stage scenarios grows. However, this does not imply that their solving times are independent of the scenario count. In particular, SDDP's computational cost and convergence behavior can still depend on the number of scenarios.

Furthermore, we conduct a generalization test to evaluate reuse across the tested instances. To simulate changes in uncertainty, the necessary uncertainty scenarios are randomly selected from the historical dataset for each test instance. A single MSNNP model, referred to as MSNNP-G (General), is trained once under the 36-3 setting and subsequently applied to all test instances without additional training. In contrast, MSNNP-S (Specific) models were independently trained for each instance; their training times are reproduced from Table \ref{tab_train} to maintain consistency. The results are shown in Table \ref{tab_general}.
\begin{table}[pos=htbp]
\centering
\small
\setlength\tabcolsep{5pt}
\begin{threeparttable}
\caption{Generalization performance of MSNNP}
\label{tab_general}
\begin{tabular}{@{}rrrrrrrr@{}}
\toprule
\multirow{2}{*}{T-S} & EF & \multicolumn{3}{c}{MSNNP-S} & \multicolumn{3}{c}{MSNNP-G} \\
\cmidrule(lr){2-2} \cmidrule(lr){3-5} \cmidrule(l){6-8}
 & Objective & Objective & Training (s) & Solving (s) & Objective & Training (s) & Solving (s) \\
\midrule
36-3 & /          & $-$7211.40 & 987.18 & 451.27 & $-$7210.24 & 987.18 & 448.12 \\
24-3 & /          & $-$4780.11 & 646.88 & 335.99 & $-$4778.02 & N/A    & 354.47 \\
15-3 & $-$2597.00 & $-$2596.18 & 418.34 & 173.90 & $-$2594.77 & N/A    & 178.81 \\
9-3  & $-$1606.50 & $-$1606.33 & 265.25 & 105.85 & $-$1602.54 & N/A    & 69.51  \\
\midrule
9-4 & $-$1570.50 & $-$1570.33 & 275.13 & 117.81 & $-$1568.54 & N/A & 184.60 \\
9-6 & /          & $-$1580.45 & 279.02 & 108.64 & $-$1576.67 & N/A & 177.15 \\
9-8 & /          & $-$1586.08 & 278.67 & 109.55 & $-$1582.30 & N/A & 194.64 \\
\bottomrule
\end{tabular}
\begin{tablenotes}
\footnotesize
\item /: model cannot be constructed with the available computational resources.
\item N/A: no training required for MSNNP-G.
\end{tablenotes}
\end{threeparttable}
\end{table}

From Table \ref{tab_general}, it is evident that MSNNP-G performs comparably to MSNNP-S, demonstrating that MSNNP is a generalizable approach. This key finding implies that a single MSNNP model can be trained \emph{offline} once and subsequently deployed across various problem instances to support decision-making. In contrast, both standard SDDP and EF must traverse the entire solution process \emph{online} for each new instance, significantly increasing computational burden and limiting their practicality in real-time applications. 

Overall, the proposed MSNNP achieves policy quality on par with EF and SDDP in \emph{convex} settings, while substantially alleviating the computational burden associated with dimensionality. As a result, MSNNP is a promising approach for large-scale MSSO problems, offering generalizability, instance-agnostic deployment, and computational efficiency.

\subsection{Results of Non-convex Problems}
In this subsection, we evaluate MSNNP on non-convex problems, the main target of the proposed framework. 
Therefore, we conduct experiments on the HTGP, which introduces non-convexity through its hydro generation constraints. A detailed problem formulation is provided in Eq. \ref{HTGP_non}, Appendix \ref{HTGP_details}, and the relevant data are illustrated in Figure \ref{HTGPsetting}. The results are presented in Table \ref{tab_non}. It starts from 9-3 rather than 12-3 because the EF model could not be constructed for 12-3.
Additionally, the fine-tuning strategy described in Algorithm \ref{psft_alg} is deployed with \(\Delta t=2\). This variant is referred to as MSNNP-F.
\begin{table}[pos=htbp]
\centering
\small
\begin{threeparttable}
\caption{Performance comparison on non-convex problems}
\label{tab_non}
\begin{tabular}{@{}rrrrrrrr@{}}
\toprule
\multirow{2}{*}{T-S} & \multicolumn{3}{c}{Solving time (s)} & \multicolumn{4}{c}{Objective} \\
\cmidrule(lr){2-4} \cmidrule(l){5-8}
 & EF & SDDP & MSNNP & EF & SDDP & MSNNP & MSNNP-F \\
\midrule
9-3  & 43200.00\tnote{1} & NS & 108.18 & 483.69\tnote{1} & NS & 484.07  & 482.91  \\
15-3 & /                 & NS & 201.27 & /               & NS & 998.14  & 967.80  \\
24-3 & /                 & NS & 321.93 & /               & NS & 2012.01 & 1913.43 \\
36-3 & /                 & NS & 476.05 & /               & NS & 3655.58 & 3451.76 \\
\bottomrule
\end{tabular}
\begin{tablenotes}
\footnotesize
\item[1] EF reached the 12-hour time limit and returned a feasible solution.
\item NS: not supported.
\item /: model cannot be constructed with the available computational resources.
\end{tablenotes}
\end{threeparttable}
\end{table}

Table \ref{tab_non} shows that the standard SDDP does not apply directly to the non-convex HTGP because the hydro generation constraint in Eq. \ref{HTGP_non} violates its convexity requirements. The EF returned a feasible solution for the smallest instance but reached the 12-hour time limit without proving optimality. For the larger instances, the EF model could not be constructed within the available computational resources because of the exponential growth of the scenarios. 
In contrast, MSNNP generated feasible solutions for all tested instances. Comparing the convex and non-convex results shows that MSNNP requires similar times in both settings because it solves small stagewise subproblems rather than the complete scenario-tree formulation. Although the non-convex HTGP introduces a bilinear constraint, this non-convexity is handled separately within each subproblem. Its computational effect is therefore less pronounced than in the EF, where the constraint is repeated throughout the complete scenario set.

The fine-tuned variant, MSNNP-F, consistently produces lower objective values than the standard MSNNP, and its benefit becomes more apparent as the planning horizon increases. Specifically, fine-tuning reduces the objective by approximately \(0.24\%\), \(3.04\%\), \(4.90\%\), and \(5.58\%\) for the 9-, 15-, 24-, and 36-stage instances, respectively. This increasing improvement suggests that approximation errors have a greater effect over longer horizons and that the proposed fine-tuning procedure can reduce their propagation across stages. Overall, MSNNP generates feasible policies for all tested non-convex instances, with online optimization times below 500 seconds. These results demonstrate its significant computational superiority, overcoming the feasibility limitations encountered by both EF and standard SDDP in such non-convex MSSO problems.
\subsection{Results of Mixed-integer Programming}
In this subsection, we evaluate the performance of the three methods in mixed-integer programming (MIP) settings, which is a specific class of non-convex problems. To facilitate this, we omit the non-convex constraints and introduce integer decision variables to represent the charging electricity from the main grid. The MIP formulation of the HTGP is presented in Eq. \ref{HTGP_mip}, Appendix \ref{HTGP_details}.
We present the detailed results in Table \ref{tab_HTGP}. For clarity, we use the notation (\(N_c\)-\(N_i\)) to denote each test configuration, where \(N_c\) and \(N_i\) indicate the number of hydrothermal units (whose decision variables are continuous) and charging units (whose decision variables are integer), respectively.
\begin{table}[pos=htbp]
\centering
\small
\caption{Performance comparison on MIP problems}
\label{tab_HTGP}
\begin{tabular}{@{}llrrrrrr@{}}
\toprule
\multirow{2}{*}{T-S} & \multirow{2}{*}{\(N_c-N_i\)} & \multicolumn{3}{c}{Solving time (s)} & \multicolumn{3}{c}{Objective} \\
\cmidrule(lr){3-5} \cmidrule(l){6-8}
 & & EF & SDDP & MSNNP & EF & SDDP & MSNNP \\
\midrule
\multirow{5}{*}{9-3} & 1-0  & 19.23  & 22.08  & 47.71 & 1048.00  & 1048.00  & 1048.93  \\
                     & 10-0 & 125.22 & 152.49 & 56.29 & 11088.00 & 11088.00 & 11106.42 \\
\cmidrule(l){2-8}
                     & 1-1  & 22.10  & 25.35  & 51.16 & 1255.90  & 1257.63  & 1255.92  \\
                     & 1-5  & 289.51 & 221.94 & 63.14 & 20992.00 & 21685.19 & 20992.64 \\
                     & 1-10 & 893.14 & 642.00 & 60.55 & 36670.00 & 37498.90 & 36778.52 \\
\bottomrule
\end{tabular}
\end{table}
Table \ref{tab_HTGP} shows that the proposed method performs well on the MIP instances. Although SDDiP implementation \citep{sddpjl} supports integer and continuous variables, its performance depends on the problem structure and the selected handler, and optimality is not guaranteed for general MIPs. In our experiments, the objective gap between SDDP and EF reaches \(3.302\%\), whereas MSNNP maintains a maximum gap of less than \(0.296\%\) relative to EF. From a computational perspective, EF continues to exhibit exponential growth in runtime as the number of variables increases. 
In summary, the proposed method provides an effective alternative for the MIP, including cases where SDDP performs poorly due to the presence of mixed-integer variables.

\section{Conclusion}
\label{conclusion}
In this paper, we developed MSNNP, a novel neural network-based framework for solving convex and non-convex multistage stochastic optimization problems. 
MSNNP uses stage-specific networks to approximate cost-to-go functions and embeds them into constrained stagewise subproblems. This structure retains explicit optimization of the decisions and constraints while avoiding construction of the complete scenario set.
We also adapted a finite-horizon error-propagation bound showing that the uniform approximation error at each stage is bounded by the sum of the downstream uniform Bellman-residual bounds. For a fixed finite horizon, this result implies uniform convergence only if the uniform Bellman-residual bounds at every stage converge to zero along a sequence of trained models. Therefore, the convergence result is conditional and motivates the proposed fine-tuning procedure, which is designed to reduce approximation errors across stages.

MSNNP was evaluated on resource allocation, inventory management, and hydrothermal generation problems under deterministic, convex stochastic, non-convex, and mixed-integer settings. For the tested convex instances, MSNNP obtained objective values within 0.14\(\%\) of those of EF and SDDP. For the non-convex instances, MSNNP generated feasible solutions for problems with up to 36 stages. In comparison, standard SDDP does not apply directly to the non-convex formulation, while the EF models could not be constructed with the available computational resources. The results also show that the fine-tuning mechanism becomes more beneficial as the planning horizon increases.

A practical benefit of MSNNP is that its cost-to-go approximations are trained offline and can be reused online for different horizons and scenario sets that share the same problem structure. However, the current framework remains problem-specific, and its solution quality depends on the coverage of the training data and the accuracy of the learned approximations. Future research will study adaptive data-generation strategies and transfer-learning methods that allow trained models to be reused across related problem structures.

\section*{Acknowledgements}
Yankai Cao acknowledges funding from the Discovery Grants Program of the Natural Sciences and Engineering Research Council of Canada (RGPIN-2019-05499) and New Frontiers in Research Fund (NFRFE-2022-00663). The authors also gratefully acknowledge the computing resources and services provided by Digital Research Alliance of Canada (www.alliancecan.ca), and Advanced Research Computing at the University of British
Columbia.

\section*{Declaration of interests}
The authors declare that they have no known competing financial interests or personal relationships that could have appeared to influence the work reported in this paper.

\section*{Declaration of generative AI use}
During the preparation of this work, we used Claude and ChatGPT to improve language and readability. After using these tools, the authors reviewed and edited the content as needed.
\printcredits

\makeatletter
\@addtoreset{equation}{section}
\@addtoreset{figure}{section}
\@addtoreset{table}{section}
\@addtoreset{algorithm}{section}
\makeatother

\renewcommand{\theequation}{\thesection.\arabic{equation}}
\renewcommand{\thefigure}{\thesection.\arabic{figure}}
\renewcommand{\thetable}{\thesection.\arabic{table}}
\renewcommand{\thealgorithm}{\thesection.\arabic{algorithm}}

\appendix
\section{Stochastic Dual Dynamic Programming}
\label{APPSDDP}
Stochastic dual dynamic programming (SDDP) is widely regarded as a state-of-the-art algorithm for solving MSSO problems under uncertainty with convex structure. Originally proposed by \citet{1985msso} for a hydrothermal scheduling problem, SDDP approximates the cost-to-go functions using piecewise-linear supporting planes constructed from Lagrangian multipliers, which are obtained through two recursive passes: a forward simulation and a backward optimization. The detailed procedure of SDDP is described in Algorithm \ref{alg:sddp}. Compared to the extensive form approach, SDDP significantly mitigates the curse of dimensionality and enables scalable decision-making over long planning horizons. However, SDDP still faces several limitations:
\begin{algorithm}[h]
\caption{SDDP}
\label{alg:sddp}
\small
\begin{algorithmic}[1]
\STATE \textbf{Initialize} lower approximations \(\hat{V}_t\), for \(t=2,\ldots,T\) with \(\hat{V}_{T+1}\equiv0\), number of forward paths \textit{J}, tolerance $\delta$, maximum number of iterations \(M\), \(\mathrm{dif}=+\infty\), \(i=0\).
\STATE \textbf{while} {\((\mathrm{dif} \geq \delta) \text{ and } (i < M)\)} \textbf{do}
    \STATE \hspace{0.5cm} \(\underline{z}=(\mathcal{T}_1\hat{V}_2)(x_0)\) \hfill \textcolor{black}{\textbullet\ lower bound}
    \STATE \hspace{0.5cm} draw $J$ samples $\{\xi_{t,j}\}_{j=1}^{J}$ from $\mathbb{S}_t$, $t = 1,\dots,T$
    \STATE \hspace{0.5cm} set $x^j_{0,i} = x_0$, $j = 1,\dots,J$
    \STATE \hspace{0.5cm} \textbf{for} {\(t = 1, \ldots, T\) and \(j = 1, \ldots, J\)} \textbf{do} \hfill \textcolor{black}{\textbullet\ forward}
        \STATE \hspace{1cm} \((x_{t,i}^j,y_{t,i}^j) \in \arg\min \big[C_t(x_t,y_t,\xi_{t,j}) + \hat{V}_{t+1}(x_t)\big]\)   
        \STATE \hspace{1cm} s.t. $(x_t,y_t)\in\mathcal{D}_t(x^j_{t-1,i},\xi_{t,j})$
    \STATE \hspace{0.5cm} \textbf{end for}
    \STATE \hspace{0.5cm} \(\bar{z} = \tfrac{1}{J}\sum_{j=1}^{J}\sum_{t=1}^{T} C_t(x^j_{t,i},y^j_{t,i},\xi_{t,j})\) \hfill \textcolor{black}{\textbullet\ upper bound update}
    \STATE \hspace{0.5cm} \textbf{for} {\(t = T, \ldots, 2\) and \(j = 1,\dots,J\)} \textbf{do} \hfill \textcolor{black}{\textbullet\ backward}
        \STATE \hspace{1cm} calculate the dual variables at $x^j_{t-1,i}$ for each realization in $\mathbb{S}_t$, and construct the supporting plane $\pi^i$ of $\mathcal{T}_t\hat{V}_{t+1}$ at $x^j_{t-1,i}$
        \STATE \hspace{1cm} update value function $\hat{V}_t \gets \max\{\hat{V}_t, \pi^i\}$
    \STATE \hspace{0.5cm} \textbf{end for}
    \STATE \hspace{0.5cm} \(\mathrm{dif} = \bar{z} - \underline{z}\), \(i=i+1\)
\STATE \textbf{end while}
\end{algorithmic}
\end{algorithm}

\begin{itemize}[leftmargin=*, label=\textbullet]
    \item \textbf{Convexity assumption:} SDDP assumes that cost-to-go functions are convex and decision variables lie within a bounded convex set. In non-convex settings, the linear cuts generated by SDDP may fail to accurately approximate the cost-to-go functions, resulting in sub-optimal solutions. While certain mathematical techniques can transform non-convex components into convex formulations, these approaches are typically problem-specific and lack general applicability. 
    \item \textbf{Computational complexity:} Although SDDP mitigates the \emph{curse of dimensionality}, the number of supporting planes and iterations grows rapidly with the state space dimension, increasing computational burden and limiting its practicality \citep{analySDDP}.  
    \item \textbf{Mixed-integer issue:} Standard SDDP struggles with problems involving integer decision variables (e.g., multistage unit commitment under uncertainty). Although extensions have been developed to handle mixed-integer problems (MIP) \citep{sddpjl, SDDiP}, they often fail to scale well in large-scale instances.
    \item \textbf{Relatively complete recourse (RCR):} SDDP relies on the RCR assumption, as forward passes are involved to generate trial values. Specifically, RCR means that starting from any feasible decision at stage \(t-1\), there always exists a feasible decision at stage \emph{t} for any realization of uncertainty. However, this assumption may be violated in real-world applications.
\end{itemize}

\section{Practical Problem Details}
\label{APPsetting}
\subsection{Quadratic Resource Allocation Problem}
\label{QRAP_details}
A Quadratic Resource Allocation Problem (QRAP) is an optimization problem that involves allocating a fixed amount of resources (\(M_\mathrm{res}\)) among multiple units (\(N_\mathrm{unit}\)) to minimize a quadratic objective function, subject to linear constraints on the total allocation and bound constraints on the decision variables. Mathematically, the simplest case can be expressed as:
\begin{align}
\label{QRAP}
    & \min \sum_{t=1}^{N_\mathrm{unit}} y_t^2 \\
    & \text{s.t.} \quad \sum_{t=1}^{N_\mathrm{unit}} y_t = M_\mathrm{res}; \quad y_t \geq 0, \; \forall t=1\ldots N_\mathrm{unit} \notag
\end{align}
The problem can be reformulated as an \(N_\mathrm{unit}\)-stage nested optimization problem:
\begin{align}
    & V_t(x_{t-1}) = \min_{y_t} \{y_t^2 + V_{t+1}(x_t)\} \\
    & \text{s.t.} \; x_t = x_{t-1} - y_t; \quad x_0 = M_\mathrm{res} \notag \\
    & 0 \leq y_t \leq x_{t-1}; \quad x_{N_\mathrm{unit}} = 0 \notag
\end{align}
Additionally, this benchmark case has a closed-form solution:
\begin{align*}
    \mathrm{obj}^* = M_\mathrm{res}^2/N_\mathrm{unit}; \quad y_t^* = M_\mathrm{res}/N_\mathrm{unit}
\end{align*}

\subsection{Inventory Management Problem}
\label{IMP_details}
\begin{figure}[pos=htbp]
  \centering
    \includegraphics[width=0.65\linewidth]{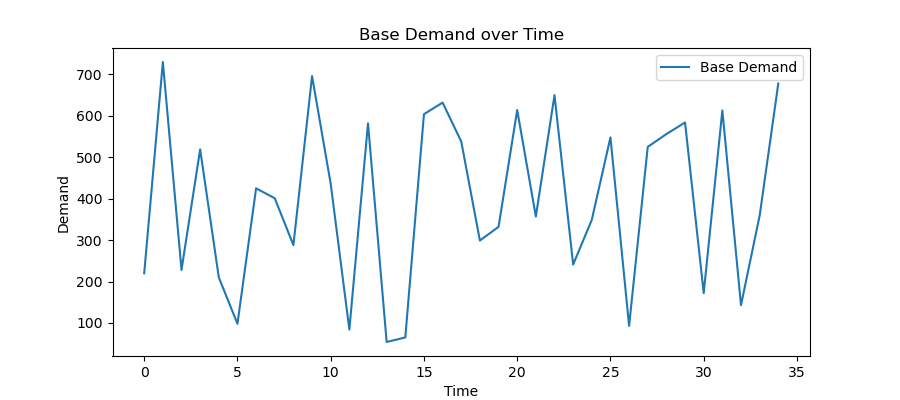}
  \caption{Historical demand of IMP}
  \label{IMPdemand}
\end{figure}

The Inventory Management Problem (IMP) is a fundamental decision-making problem in economics. At each stage, demand is uncertain and modeled as \(d_{t,\xi} = d_t^\mathrm{base} + \xi_t \), where \(d_t^\mathrm{base}\) is the historical demand and \(\xi_t\) represents a stochastic fluctuation.  The decision maker must determine the optimal inventory order to meet this uncertain demand. Inventory serves as the state variable and can be carried over between stages. Additionally, unsold inventory incurs holding costs, while unmet demand results in lost sales. The objective of the IMP is to maximize the expected total profit over \emph{T} stages. The general formulation of the IMP is given as follows: 
\begin{align}
\label{IMP}
    & \max\sum_{t=1}^T\mathbb{E}_{d_{t,\xi}}{C_t(I_t,y_t,d_{t,\xi})}\\
    & \text{s.t.} \quad  0 \leq s_{t,\xi} \leq d_{t,\xi}; \quad s_{t,\xi} \leq  I_t + y_t \notag \\
    & \quad \quad \; I_{t+1} \geq 0; \quad I_{t+1} = I_t + y_t - s_{t,\xi} \notag \\
    & \quad \quad \; C_t(I_t,y_t, d_{t,\xi}) = c_p\times s_{t,\xi} - c_b \times y_t - c_\mathrm{hold} \times \max(I_t+y_t-s_{t,\xi},0) \notag
\end{align}
where \(y_t\) indicates the decision variables, corresponding to the quantity of inventory ordered. The inventory level $I_{t+1}$ is the state $x_t$ here. \(d_{t,\xi}\) and \(s_{t,\xi}\) represent the uncertain demand and sales, respectively. The parameters \(c_p, c_b\) and \(c_\mathrm{hold}\) correspond to the selling price, buying cost, and holding costs, respectively. Additionally, the historical demand data are shown in Figure \ref{IMPdemand}.

\subsection{Hydrothermal Generation Problem}
\label{HTGP_details}
\subsubsection{HTGP with Detailed Operational Constraints} The Hydrothermal Generation Problem (HTGP) is a classic and critical optimization problem in power system operations. It aims to determine an optimal operation strategy that meets electricity demand over a given scheduling horizon while minimizing operating costs and satisfying operational constraints. Decisions made at each stage influence future states, and the inherent uncertainty in future water inflows adds complexity to the problem, making it a multistage stochastic optimization problem. Following \citet{sddpjl}, the uncertain water inflow is modeled as a base inflow with added stochastic fluctuations, \(\text{inflow}_{\xi} = \text{inflow} + \xi \). Then the mathematical formulation of HTGP can be expressed as:
\begin{align}
\label{HTGP_non}
    & \min \sum_{t=1}^T \mathbb{E}_{\boldsymbol{\xi}} \{c_t^{H}\} \\
    & \text{s.t.} \quad x_t^\mathrm{in} = x_{t-1}^\mathrm{out} \notag\\
    & 0 \leq \mathrm{spill}_t \leq x_t ; \quad \underline{x} \leq x_t \leq \overline{x} \notag \\
    & 0 \leq \mathrm{PH}_t \leq \overline{\mathrm{PH}}; \quad \underline{\mathrm{PT}} \leq \mathrm{PT}_t \leq \overline{\mathrm{PT}} \notag \\
    & \mathrm{PT}_{t,\xi} + \mathrm{PH}_{t,\xi} = d_t, \forall t,\xi \notag \\ 
    & c_t^H = a_1(\mathrm{PT}_{t,\xi})^2 + a_2(\mathrm{PT}_{t,\xi}) + a_3, \forall t,\xi \notag \\
    & x_t^\mathrm{out} = x_t^\mathrm{in} + \text{inflow}_\xi - q_{t,\xi} - \mathrm{spill}_{t,\xi}, \forall t,\xi \notag \\
    & h_{t,\xi} = h_0 + \kappa \frac{x_t^\mathrm{in}+x_t^\mathrm{out}}{2}\notag \\
    & \mathrm{PH}_{t,\xi}= \gamma h_{t,\xi} q_{t,\xi}; \quad 0 \le q_{t,\xi} \le \bar{q}, \notag 
\end{align}
where \(y_t:=\{\mathrm{PT}_t, \mathrm{\mathrm{PH}}_t, q_{t}, \mathrm{spill}_t\}\) represents all decision variables, including thermal generation \(\mathrm{PT}_t\), hydro generation \(\mathrm{PH}_t\),  total turbine water volume \(q_{t,\xi}\), and reservoir spillage \(\mathrm{spill}_t\). The uncertain water inflow is denoted by \(\text{inflow}_\xi\), and \(d_t\) represents the electricity demand. The state variable \(x_t\) corresponds to the reservoir volume, which includes both inflow \emph{in} and outflow \emph{out} components. The \(c_t^{H}\) indicates thermal generation cost, represented by the quadratic functions. \(h_{t,\xi}\) is the effective hydraulic head, \(\kappa>0\) relates storage volume to head, and \(\gamma>0\) indicates the efficiency of hydro generation.

\subsubsection{Simplified HTGP} To evaluate the three methods in a mixed-integer setting, we replace the thermal generation cost with a linear function, remove the nonlinear non-convex constraints,  and introduce an integer decision variable, namely the charging amount from the main grid \(G_t\), and its corresponding charging cost \(c_t^G\). Then the MIP version of HTGP can be expressed as:
\begin{align}
\label{HTGP_mip}
    & \min \sum_{t=1}^T \mathbb{E}_{\boldsymbol{\xi}} \{c_t^{H,\mathrm{lin}}\cdot \mathrm{PT}_{t,\xi} + c_t^G\cdot G_{t,\xi} \} \\
    & \text{s.t.} \quad x_t^\mathrm{in} = x_{t-1}^\mathrm{out} \notag \\
    & \underline{x} \leq x_t \leq \overline{x}; \quad 0 \leq \mathrm{PH}_t \leq x_t\notag \\
    & \underline{\mathrm{PT}} \leq \mathrm{PT}_t \leq \overline{\mathrm{PT}}; \quad 0 \leq \mathrm{spill}_t \leq x_t \notag \\
    & G_{t,\xi} \in \mathbb{Z}, \;\; 0 \leq G_{t,\xi} \leq \overline{G} \notag \\
    & G_{t,\xi} + \mathrm{PT}_{t,\xi} + \mathrm{PH}_{t,\xi} = d_t, \forall t,\xi \notag \\ 
    & x_t^\mathrm{out} = x_t^\mathrm{in} + \text{inflow}_\xi - \mathrm{PH}_{t,\xi} - \mathrm{spill}_{t,\xi}, \forall t,\xi \notag 
\end{align}

\begin{figure}[pos=htbp]
  \centering
  \subfloat[\footnotesize Thermal generation cost\label{fig:cost}]{%
    \includegraphics[width=0.65\textwidth]{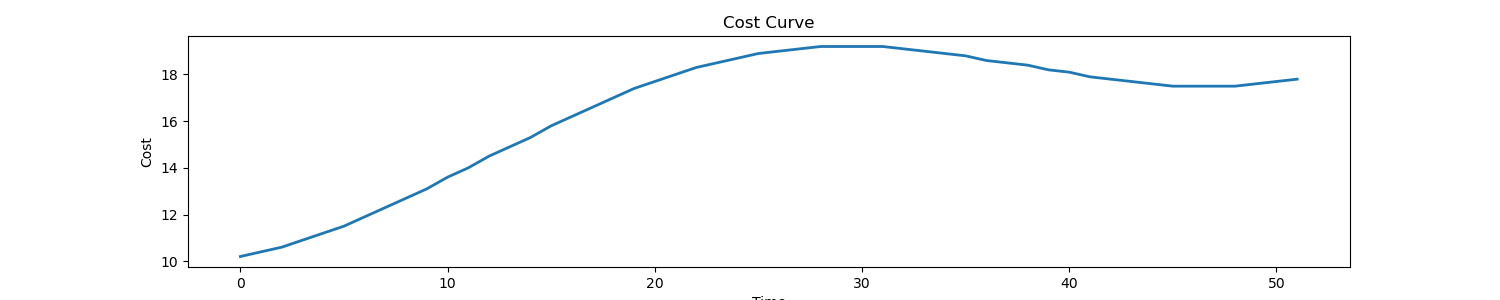}
  }
  \hfill
  \subfloat[\footnotesize Base electricity demand\label{fig:demand}]{%
    \includegraphics[width=0.65\textwidth]{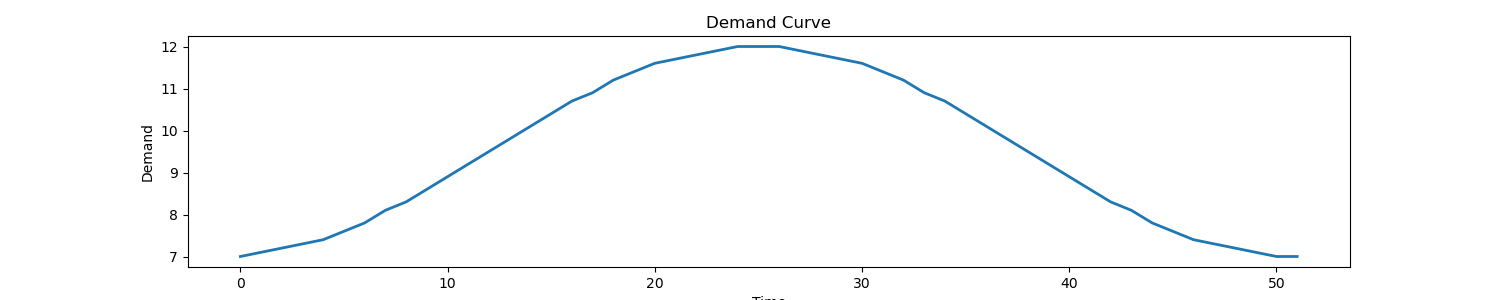}
  }
  \hfill
  \subfloat[\footnotesize Water inflow\label{fig:inflow}]{%
    \includegraphics[width=0.65\textwidth]{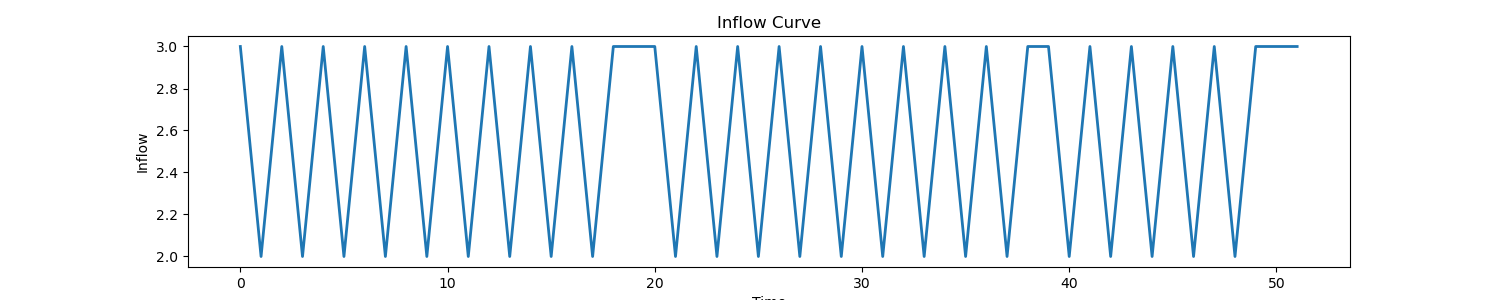}
  }
  \caption{Problem setting of HTGP}
  \label{HTGPsetting}
\end{figure}

Additionally, details on the problem settings, including thermal generation costs, electricity demand, and historical water inflow data, are shown in Figure \ref{HTGPsetting}.

\clearpage

% \clearpage
% \bibliographystyle{cas-model2-names}
\bibliographystyle{elsarticle-num-names}
\bibliography{ref}

\begin{thebibliography}{46}
\expandafter\ifx\csname natexlab\endcsname\relax\def\natexlab#1{#1}\fi
\providecommand{\url}[1]{\texttt{#1}}
\providecommand{\href}[2]{#2}
\providecommand{\path}[1]{#1}
\providecommand{\DOIprefix}{doi:}
\providecommand{\ArXivprefix}{arXiv:}
\providecommand{\URLprefix}{URL: }
\providecommand{\Pubmedprefix}{pmid:}
\providecommand{\doi}[1]{\href{http://dx.doi.org/#1}{\path{#1}}}
\providecommand{\Pubmed}[1]{\href{pmid:#1}{\path{#1}}}
\providecommand{\bibinfo}[2]{#2}
\ifx\xfnm\relax \def\xfnm[#1]{\unskip,\space#1}\fi
%Type = Article
\bibitem[{Powell(2019)}]{powell_framework_SP_2019}
\bibinfo{author}{W.~B. Powell},
\newblock \bibinfo{title}{A unified framework for stochastic optimization},
\newblock \bibinfo{journal}{European Journal of Operational Research}
  \bibinfo{volume}{275} (\bibinfo{year}{2019}) \bibinfo{pages}{795--821}.
%Type = Article
\bibitem[{Liu et~al.(2023)Liu, Cheng, Cheng, Liu, Lu, and
  Jiang}]{Liu_RLenergy_2023}
\bibinfo{author}{D.~Liu}, \bibinfo{author}{P.~Cheng},
  \bibinfo{author}{J.~Cheng}, \bibinfo{author}{J.~Liu},
  \bibinfo{author}{M.~Lu}, \bibinfo{author}{F.~Jiang},
\newblock \bibinfo{title}{Improved reinforcement learning-based real-time
  energy scheduling for prosumer with elastic loads in smart grid},
\newblock \bibinfo{journal}{Knowledge-Based Systems} \bibinfo{volume}{280}
  (\bibinfo{year}{2023}) \bibinfo{pages}{111004}.
%Type = Article
\bibitem[{Favereau et~al.(2023)Favereau, Lorca, and
  Negrete-Pincetic}]{MSROhydro_2023}
\bibinfo{author}{M.~Favereau}, \bibinfo{author}{A.~Lorca},
  \bibinfo{author}{M.~Negrete-Pincetic},
\newblock \bibinfo{title}{Multistage adaptive robust optimization for the
  hydrothermal scheduling problem},
\newblock \bibinfo{journal}{Computers \& Operations Research}
  \bibinfo{volume}{150} (\bibinfo{year}{2023}) \bibinfo{pages}{106051}.
%Type = Article
\bibitem[{Boute et~al.(2022)Boute, Gijsbrechts, Van~Jaarsveld, and
  Vanvuchelen}]{IC_2022}
\bibinfo{author}{R.~N. Boute}, \bibinfo{author}{J.~Gijsbrechts},
  \bibinfo{author}{W.~Van~Jaarsveld}, \bibinfo{author}{N.~Vanvuchelen},
\newblock \bibinfo{title}{Deep reinforcement learning for inventory control: A
  roadmap},
\newblock \bibinfo{journal}{European Journal of Operational Research}
  \bibinfo{volume}{298} (\bibinfo{year}{2022}) \bibinfo{pages}{401--412}.
%Type = Book
\bibitem[{Pflug and Pichler(2014)}]{MSSObook}
\bibinfo{author}{G.~C. Pflug}, \bibinfo{author}{A.~Pichler},
  \bibinfo{title}{Multistage stochastic optimization},
  \bibinfo{publisher}{Springer}, \bibinfo{year}{2014}.
%Type = Article
\bibitem[{F{\"u}llner and Rebennack(2025)}]{SDDP_review_2025}
\bibinfo{author}{C.~F{\"u}llner}, \bibinfo{author}{S.~Rebennack},
\newblock \bibinfo{title}{Stochastic dual dynamic programming and its variants:
  A review},
\newblock \bibinfo{journal}{SIAM Review} \bibinfo{volume}{67}
  (\bibinfo{year}{2025}) \bibinfo{pages}{415--539}.
%Type = Article
\bibitem[{Pereira and Pinto(1991)}]{91MP}
\bibinfo{author}{M.~V. Pereira}, \bibinfo{author}{L.~M. Pinto},
\newblock \bibinfo{title}{Multi-stage stochastic optimization applied to energy
  planning},
\newblock \bibinfo{journal}{Mathematical Programming} \bibinfo{volume}{52}
  (\bibinfo{year}{1991}) \bibinfo{pages}{359--375}.
%Type = Article
\bibitem[{Zou et~al.(2019)Zou, Ahmed, and Sun}]{SDDiP}
\bibinfo{author}{J.~Zou}, \bibinfo{author}{S.~Ahmed}, \bibinfo{author}{X.~A.
  Sun},
\newblock \bibinfo{title}{Stochastic dual dynamic integer programming},
\newblock \bibinfo{journal}{Mathematical Programming} \bibinfo{volume}{175}
  (\bibinfo{year}{2019}) \bibinfo{pages}{461--502}.
%Type = Article
\bibitem[{Ahmed et~al.(2022)Ahmed, Cabral, and Freitas Paulo~da
  Costa}]{Ahmed_SLDP_2022}
\bibinfo{author}{S.~Ahmed}, \bibinfo{author}{F.~G. Cabral},
  \bibinfo{author}{B.~Freitas Paulo~da Costa},
\newblock \bibinfo{title}{Stochastic {Lipschitz} dynamic programming},
\newblock \bibinfo{journal}{Mathematical Programming} \bibinfo{volume}{191}
  (\bibinfo{year}{2022}) \bibinfo{pages}{755--793}.
%Type = Article
\bibitem[{Zhang and Sun(2022)}]{Zhang_Sun_MINLP_2022}
\bibinfo{author}{S.~Zhang}, \bibinfo{author}{X.~A. Sun},
\newblock \bibinfo{title}{Stochastic dual dynamic programming for multistage
  stochastic mixed-integer nonlinear optimization},
\newblock \bibinfo{journal}{Mathematical Programming} \bibinfo{volume}{196}
  (\bibinfo{year}{2022}) \bibinfo{pages}{935--985}.
%Type = Article
\bibitem[{F{\"u}llner and Rebennack(2022)}]{Fullner_NCNBD_2022}
\bibinfo{author}{C.~F{\"u}llner}, \bibinfo{author}{S.~Rebennack},
\newblock \bibinfo{title}{Non-convex nested {Benders} decomposition},
\newblock \bibinfo{journal}{Mathematical Programming} \bibinfo{volume}{196}
  (\bibinfo{year}{2022}) \bibinfo{pages}{987--1024}.
%Type = Article
\bibitem[{Bellman(1966)}]{DP}
\bibinfo{author}{R.~Bellman},
\newblock \bibinfo{title}{Dynamic programming},
\newblock \bibinfo{journal}{Science} \bibinfo{volume}{153}
  (\bibinfo{year}{1966}) \bibinfo{pages}{34--37}.
%Type = Book
\bibitem[{Powell(2007)}]{ADP}
\bibinfo{author}{W.~B. Powell}, \bibinfo{title}{Approximate Dynamic
  Programming: Solving the curses of dimensionality}, volume
  \bibinfo{volume}{703}, \bibinfo{publisher}{John Wiley \& Sons},
  \bibinfo{year}{2007}.
%Type = Article
\bibitem[{Yuan et~al.(2022)Yuan, Zhang, Yu, Chen, Li, and
  Zhang}]{Yuan_ADPgrid_2022}
\bibinfo{author}{J.~Yuan}, \bibinfo{author}{G.~Zhang}, \bibinfo{author}{S.~S.
  Yu}, \bibinfo{author}{Z.~Chen}, \bibinfo{author}{Z.~Li},
  \bibinfo{author}{Y.~Zhang},
\newblock \bibinfo{title}{A multi-timescale smart grid energy management system
  based on adaptive dynamic programming and {Multi-NN} fusion prediction
  method},
\newblock \bibinfo{journal}{Knowledge-Based Systems} \bibinfo{volume}{241}
  (\bibinfo{year}{2022}) \bibinfo{pages}{108284}.
%Type = Article
\bibitem[{Liu et~al.(2021)Liu, Yang, Gao, Nazari, and
  Thiruvady}]{Liu_HDPriver_2021}
\bibinfo{author}{B.~Liu}, \bibinfo{author}{J.~Yang}, \bibinfo{author}{L.~Gao},
  \bibinfo{author}{A.~Nazari}, \bibinfo{author}{D.~Thiruvady},
\newblock \bibinfo{title}{Bio-inspired heuristic dynamic programming for
  high-precision real-time flow control in a multi-tributary river system},
\newblock \bibinfo{journal}{Knowledge-Based Systems} \bibinfo{volume}{230}
  (\bibinfo{year}{2021}) \bibinfo{pages}{107381}.
%Type = Article
\bibitem[{Lee et~al.(2023)Lee, Bae, Kim, and Lee}]{func_learn_2023}
\bibinfo{author}{J.~Lee}, \bibinfo{author}{S.~Bae}, \bibinfo{author}{W.~C.
  Kim}, \bibinfo{author}{Y.~Lee},
\newblock \bibinfo{title}{Value function gradient learning for large-scale
  multistage stochastic programming problems},
\newblock \bibinfo{journal}{European Journal of Operational Research}
  \bibinfo{volume}{308} (\bibinfo{year}{2023}) \bibinfo{pages}{321--335}.
%Type = Article
\bibitem[{Shapiro(1991)}]{1991SAA}
\bibinfo{author}{A.~Shapiro},
\newblock \bibinfo{title}{Asymptotic analysis of stochastic programs},
\newblock \bibinfo{journal}{Annals of Operations Research} \bibinfo{volume}{30}
  (\bibinfo{year}{1991}) \bibinfo{pages}{169--186}.
%Type = Article
\bibitem[{Bertsekas(2010)}]{DPOC_2010}
\bibinfo{author}{D.~P. Bertsekas},
\newblock \bibinfo{title}{Dynamic programming and optimal control 3rd edition,
  volume ii},
\newblock \bibinfo{journal}{Belmont, MA: Athena} \bibinfo{volume}{965}
  (\bibinfo{year}{2010}).
%Type = Article
\bibitem[{Crandall and Tartar(1980)}]{nonexpansive_1980}
\bibinfo{author}{M.~G. Crandall}, \bibinfo{author}{L.~Tartar},
\newblock \bibinfo{title}{Some relations between nonexpansive and order
  preserving mappings},
\newblock \bibinfo{journal}{Proceedings of the American Mathematical Society}
  \bibinfo{volume}{78} (\bibinfo{year}{1980}) \bibinfo{pages}{385--390}.
%Type = Article
\bibitem[{Grimstad and Andersson(2019)}]{relurefor}
\bibinfo{author}{B.~Grimstad}, \bibinfo{author}{H.~Andersson},
\newblock \bibinfo{title}{{ReLU} networks as surrogate models in mixed-integer
  linear programs},
\newblock \bibinfo{journal}{Computers \& Chemical Engineering}
  \bibinfo{volume}{131} (\bibinfo{year}{2019}) \bibinfo{pages}{106580}.
%Type = Article
\bibitem[{Ceccon et~al.(2022)Ceccon, Jalving, Haddad, Thebelt, Tsay, Laird, and
  Misener}]{omlt}
\bibinfo{author}{F.~Ceccon}, \bibinfo{author}{J.~Jalving},
  \bibinfo{author}{J.~Haddad}, \bibinfo{author}{A.~Thebelt},
  \bibinfo{author}{C.~Tsay}, \bibinfo{author}{C.~D. Laird},
  \bibinfo{author}{R.~Misener},
\newblock \bibinfo{title}{{OMLT}: Optimization \& machine learning toolkit},
\newblock \bibinfo{journal}{Journal of Machine Learning Research}
  \bibinfo{volume}{23} (\bibinfo{year}{2022}) \bibinfo{pages}{1--8}.
%Type = Article
\bibitem[{Lomuscio and Maganti(2017)}]{bigM}
\bibinfo{author}{A.~Lomuscio}, \bibinfo{author}{L.~Maganti},
\newblock \bibinfo{title}{An approach to reachability analysis for feed-forward
  {ReLU} neural networks},
\newblock \bibinfo{journal}{arXiv:1706.07351}  (\bibinfo{year}{2017}).
%Type = Article
\bibitem[{Dai et~al.(2021)Dai, Xue, Syed, Schuurmans, and Dai}]{NeuSDDP}
\bibinfo{author}{H.~Dai}, \bibinfo{author}{Y.~Xue}, \bibinfo{author}{Z.~Syed},
  \bibinfo{author}{D.~Schuurmans}, \bibinfo{author}{B.~Dai},
\newblock \bibinfo{title}{Neural stochastic dual dynamic programming},
\newblock \bibinfo{journal}{arXiv preprint arXiv:2112.00874}
  (\bibinfo{year}{2021}).
%Type = Article
\bibitem[{Kim et~al.(2024)Kim, Park, Bae, and Kim}]{TranSDDP_2024}
\bibinfo{author}{C.~Kim}, \bibinfo{author}{J.~Park}, \bibinfo{author}{H.~Bae},
  \bibinfo{author}{W.~C. Kim},
\newblock \bibinfo{title}{Transformer-based stagewise decomposition for
  large-scale multistage stochastic optimization},
\newblock \bibinfo{journal}{arXiv preprint arXiv:2404.02583}
  (\bibinfo{year}{2024}).
%Type = Inproceedings
\bibitem[{Bae et~al.(2023)Bae, Lee, Kim, and Lee}]{DVFN_2023}
\bibinfo{author}{H.~Bae}, \bibinfo{author}{J.~Lee}, \bibinfo{author}{W.~C.
  Kim}, \bibinfo{author}{Y.~Lee},
\newblock \bibinfo{title}{Deep value function networks for large-scale
  multistage stochastic programs},
\newblock in: \bibinfo{booktitle}{International Conference on Artificial
  Intelligence and Statistics}, \bibinfo{organization}{PMLR},
  \bibinfo{year}{2023}, pp. \bibinfo{pages}{11267--11287}.
%Type = Article
\bibitem[{Chen and Luedtke(2022)}]{Chen_Luedtke_Lagrangian_2022}
\bibinfo{author}{R.~Chen}, \bibinfo{author}{J.~Luedtke},
\newblock \bibinfo{title}{On generating {Lagrangian} cuts for two-stage
  stochastic integer programs},
\newblock \bibinfo{journal}{INFORMS Journal on Computing} \bibinfo{volume}{34}
  (\bibinfo{year}{2022}) \bibinfo{pages}{2332--2349}.
%Type = Article
\bibitem[{Bodur et~al.(2017)Bodur, Dash, G{\"u}nl{\"u}k, and
  Luedtke}]{Bodur_strengthened_2017}
\bibinfo{author}{M.~Bodur}, \bibinfo{author}{S.~Dash},
  \bibinfo{author}{O.~G{\"u}nl{\"u}k}, \bibinfo{author}{J.~Luedtke},
\newblock \bibinfo{title}{Strengthened {Benders} cuts for stochastic integer
  programs with continuous recourse},
\newblock \bibinfo{journal}{INFORMS Journal on Computing} \bibinfo{volume}{29}
  (\bibinfo{year}{2017}) \bibinfo{pages}{77--91}.
%Type = Article
\bibitem[{Li et~al.(2011)Li, Tomasgard, and Barton}]{Li_NGBD_2011}
\bibinfo{author}{X.~Li}, \bibinfo{author}{A.~Tomasgard}, \bibinfo{author}{P.~I.
  Barton},
\newblock \bibinfo{title}{Nonconvex generalized {Benders} decomposition for
  stochastic separable mixed-integer nonlinear programs},
\newblock \bibinfo{journal}{Journal of optimization theory and applications}
  \bibinfo{volume}{151} (\bibinfo{year}{2011}) \bibinfo{pages}{425--454}.
%Type = Article
\bibitem[{Li and Grossmann(2019)}]{Li_Grossmann_GBD_2019}
\bibinfo{author}{C.~Li}, \bibinfo{author}{I.~E. Grossmann},
\newblock \bibinfo{title}{A generalized {Benders} decomposition-based branch
  and cut algorithm for two-stage stochastic programs with nonconvex
  constraints and mixed-binary first and second stage variables},
\newblock \bibinfo{journal}{Journal of Global Optimization}
  \bibinfo{volume}{75} (\bibinfo{year}{2019}) \bibinfo{pages}{247--272}.
%Type = Article
\bibitem[{Fischetti and Jo(2018)}]{2018DNNtoMIP}
\bibinfo{author}{M.~Fischetti}, \bibinfo{author}{J.~Jo},
\newblock \bibinfo{title}{Deep neural networks and mixed integer linear
  optimization},
\newblock \bibinfo{journal}{Constraints} \bibinfo{volume}{23}
  (\bibinfo{year}{2018}) \bibinfo{pages}{296--309}.
%Type = Article
\bibitem[{Anderson et~al.(2020)Anderson, Huchette, Ma, Tjandraatmadja, and
  Vielma}]{2020strongMIPforDNN}
\bibinfo{author}{R.~Anderson}, \bibinfo{author}{J.~Huchette},
  \bibinfo{author}{W.~Ma}, \bibinfo{author}{C.~Tjandraatmadja},
  \bibinfo{author}{J.~P. Vielma},
\newblock \bibinfo{title}{Strong mixed-integer programming formulations for
  trained neural networks},
\newblock \bibinfo{journal}{Mathematical Programming} \bibinfo{volume}{183}
  (\bibinfo{year}{2020}) \bibinfo{pages}{3--39}.
%Type = Article
\bibitem[{Tsay et~al.(2021)Tsay, Kronqvist, Thebelt, and Misener}]{partrelu}
\bibinfo{author}{C.~Tsay}, \bibinfo{author}{J.~Kronqvist},
  \bibinfo{author}{A.~Thebelt}, \bibinfo{author}{R.~Misener},
\newblock \bibinfo{title}{Partition-based formulations for mixed-integer
  optimization of trained {ReLU} neural networks},
\newblock \bibinfo{journal}{Advances in neural information processing systems}
  \bibinfo{volume}{34} (\bibinfo{year}{2021}) \bibinfo{pages}{3068--3080}.
%Type = Article
\bibitem[{Yang et~al.(2022)Yang, Balaprakash, and Leyffer}]{2022COA}
\bibinfo{author}{D.~Yang}, \bibinfo{author}{P.~Balaprakash},
  \bibinfo{author}{S.~Leyffer},
\newblock \bibinfo{title}{Modeling design and control problems involving neural
  network surrogates},
\newblock \bibinfo{journal}{Computational Optimization and Applications}
  \bibinfo{volume}{83} (\bibinfo{year}{2022}) \bibinfo{pages}{759--800}.
%Type = Article
\bibitem[{Bergman et~al.(2022)Bergman, Huang, Brooks, Lodi, and
  Raghunathan}]{JAnos}
\bibinfo{author}{D.~Bergman}, \bibinfo{author}{T.~Huang},
  \bibinfo{author}{P.~Brooks}, \bibinfo{author}{A.~Lodi},
  \bibinfo{author}{A.~U. Raghunathan},
\newblock \bibinfo{title}{{JANOS}: an integrated predictive and prescriptive
  modeling framework},
\newblock \bibinfo{journal}{INFORMS Journal on Computing} \bibinfo{volume}{34}
  (\bibinfo{year}{2022}) \bibinfo{pages}{807--816}.
%Type = Article
\bibitem[{Patel et~al.(2022)Patel, Dumouchelle, Khalil, and Bodur}]{2022Neu2sp}
\bibinfo{author}{R.~M. Patel}, \bibinfo{author}{J.~Dumouchelle},
  \bibinfo{author}{E.~Khalil}, \bibinfo{author}{M.~Bodur},
\newblock \bibinfo{title}{{Neur2sp}: Neural two-stage stochastic programming},
\newblock \bibinfo{journal}{Advances in neural information processing systems}
  \bibinfo{volume}{35} (\bibinfo{year}{2022}) \bibinfo{pages}{23992--24005}.
%Type = Article
\bibitem[{Oroojlooyjadid et~al.(2022)Oroojlooyjadid, Nazari, Snyder, and
  Tak{\'a}{\v{c}}}]{2022MSOMbeer}
\bibinfo{author}{A.~Oroojlooyjadid}, \bibinfo{author}{M.~Nazari},
  \bibinfo{author}{L.~V. Snyder}, \bibinfo{author}{M.~Tak{\'a}{\v{c}}},
\newblock \bibinfo{title}{A deep q-network for the beer game: Deep
  reinforcement learning for inventory optimization},
\newblock \bibinfo{journal}{Manufacturing \& Service Operations Management}
  \bibinfo{volume}{24} (\bibinfo{year}{2022}) \bibinfo{pages}{285--304}.
%Type = Article
\bibitem[{Schneckenreither et~al.(2022)Schneckenreither, Haeussler, and
  Peiro}]{DRL_Plan_2022}
\bibinfo{author}{M.~Schneckenreither}, \bibinfo{author}{S.~Haeussler},
  \bibinfo{author}{J.~Peiro},
\newblock \bibinfo{title}{Average reward adjusted deep reinforcement learning
  for order release planning in manufacturing},
\newblock \bibinfo{journal}{Knowledge-Based Systems} \bibinfo{volume}{247}
  (\bibinfo{year}{2022}) \bibinfo{pages}{108765}.
%Type = Article
\bibitem[{Mazyavkina et~al.(2021)Mazyavkina, Sviridov, Ivanov, and
  Burnaev}]{RL_survey_2021}
\bibinfo{author}{N.~Mazyavkina}, \bibinfo{author}{S.~Sviridov},
  \bibinfo{author}{S.~Ivanov}, \bibinfo{author}{E.~Burnaev},
\newblock \bibinfo{title}{Reinforcement learning for combinatorial
  optimization: A survey},
\newblock \bibinfo{journal}{Computers \& Operations Research}
  \bibinfo{volume}{134} (\bibinfo{year}{2021}) \bibinfo{pages}{105400}.
%Type = Article
\bibitem[{Wang and Tang(2021)}]{DRL_review_2021}
\bibinfo{author}{Q.~Wang}, \bibinfo{author}{C.~Tang},
\newblock \bibinfo{title}{Deep reinforcement learning for transportation
  network combinatorial optimization: A survey},
\newblock \bibinfo{journal}{Knowledge-Based Systems} \bibinfo{volume}{233}
  (\bibinfo{year}{2021}) \bibinfo{pages}{107526}.
%Type = Article
\bibitem[{Hart et~al.(2011)Hart, Watson, and Woodruff}]{pyomo}
\bibinfo{author}{W.~E. Hart}, \bibinfo{author}{J.-P. Watson},
  \bibinfo{author}{D.~L. Woodruff},
\newblock \bibinfo{title}{{Pyomo}: modeling and solving mathematical programs
  in {Python}},
\newblock \bibinfo{journal}{Mathematical Programming Computation}
  \bibinfo{volume}{3} (\bibinfo{year}{2011}) \bibinfo{pages}{219--260}.
%Type = Misc
\bibitem[{{Gurobi Optimization, LLC}(2024)}]{gurobi}
\bibinfo{author}{{Gurobi Optimization, LLC}}, \bibinfo{title}{{Gurobi Optimizer
  Reference Manual}}, \bibinfo{year}{2024}. \URLprefix
  \url{https://www.gurobi.com}.
%Type = Article
\bibitem[{Katoh and Ibaraki(1998)}]{QRAP}
\bibinfo{author}{N.~Katoh}, \bibinfo{author}{T.~Ibaraki},
\newblock \bibinfo{title}{Resource allocation problems},
\newblock \bibinfo{journal}{Handbook of Combinatorial Optimization}
  (\bibinfo{year}{1998}) \bibinfo{pages}{905--1006}.
%Type = Book
\bibitem[{Porteus(2002)}]{2002inventory}
\bibinfo{author}{E.~L. Porteus}, \bibinfo{title}{Foundations of stochastic
  inventory theory}, \bibinfo{publisher}{Stanford University Press},
  \bibinfo{year}{2002}.
%Type = Article
\bibitem[{Dowson and Kapelevich(2021)}]{sddpjl}
\bibinfo{author}{O.~Dowson}, \bibinfo{author}{L.~Kapelevich},
\newblock \bibinfo{title}{{SDDP}.jl: a {Julia} package for stochastic dual
  dynamic programming},
\newblock \bibinfo{journal}{INFORMS Journal on Computing} \bibinfo{volume}{33}
  (\bibinfo{year}{2021}) \bibinfo{pages}{27--33}.
%Type = Article
\bibitem[{Pereira and Pinto(1985)}]{1985msso}
\bibinfo{author}{M.~V. Pereira}, \bibinfo{author}{L.~M. Pinto},
\newblock \bibinfo{title}{Stochastic optimization of a multireservoir
  hydroelectric system: A decomposition approach},
\newblock \bibinfo{journal}{Water resources research} \bibinfo{volume}{21}
  (\bibinfo{year}{1985}) \bibinfo{pages}{779--792}.
%Type = Article
\bibitem[{Shapiro(2011)}]{analySDDP}
\bibinfo{author}{A.~Shapiro},
\newblock \bibinfo{title}{Analysis of stochastic dual dynamic programming
  method},
\newblock \bibinfo{journal}{European Journal of Operational Research}
  \bibinfo{volume}{209} (\bibinfo{year}{2011}) \bibinfo{pages}{63--72}.

\end{thebibliography}

\end{document}